\documentclass[table]{ai2style/ai2}

\usepackage{xspace}
\newcommand{\eg}{e.g.\xspace}

\newcommand{\vs}{vs.\xspace}

\usepackage{cuted} %

\usepackage{currfile} %

\usepackage{caption} %
\usepackage{pgfplots} %
\usepackage{colortbl} %
\pgfplotsset{compat=1.17}

\newcommand{\ih}{\rlap{$^\dagger$}} %

\usepackage{booktabs}
\usepackage{arydshln}
\usepackage{pifont}
\newcommand{\cmark}{{\color{green!60!black}\ding{51}}}
\newcommand{\xmark}{{\color{red!80!black}\ding{55}}}
\usepackage{float} %

\usepackage{multirow}
\usepackage{makecell}
\usepackage{listings}
\usepackage{tabularx}
\colorlet{oursbg}{ai2pink!10}
\newcommand{\ourmodel}{\textsc{MolmoWeb2}\xspace}
\newcommand{\ourdata}{\textsc{MolmoWebMix2}\xspace}

\title{
  \ourmodel: Advancing Open Visual Web Agents with Reinforcement Learning
}

\DeclareRobustCommand{\affAI}{\includegraphics[height=0.55em]{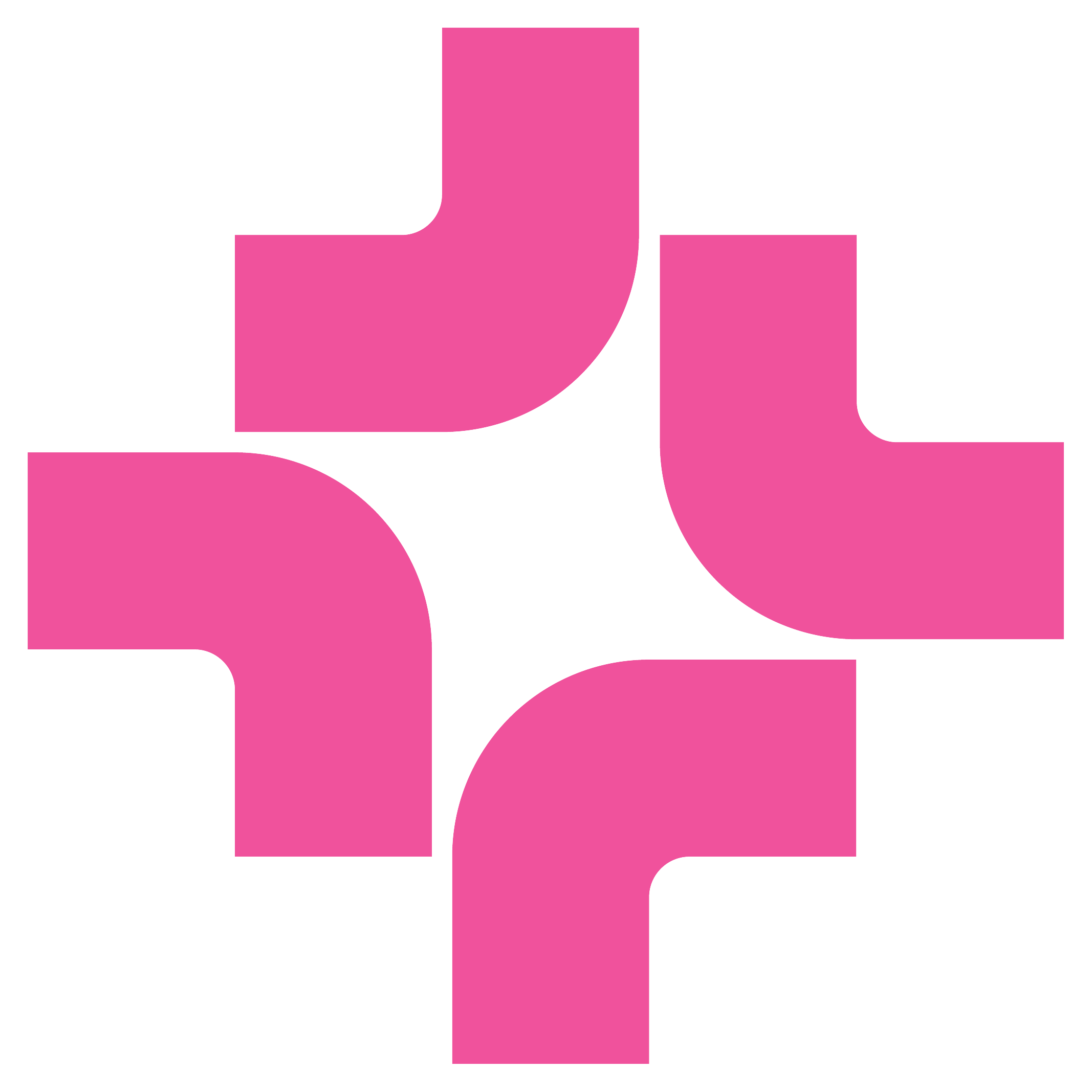}}
\DeclareRobustCommand{\affUW}{\includegraphics[height=0.5em]{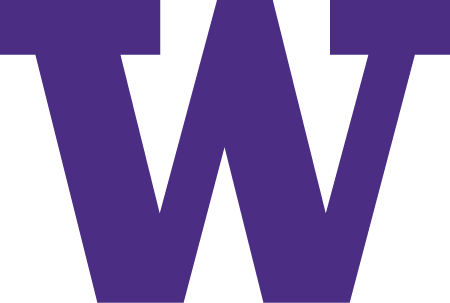}}
\DeclareRobustCommand{\affCMU}{\includegraphics[height=0.55em]{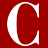}}
\authorOne[\affAI,\spadesuit]{Peter Sushko}
\authorOne[\affAI,\affUW]{Guang Yang}
\authorOne[\affAI,\affCMU]{Mingqian Zheng}
\authorOne[\affAI,\affUW]{Shakti Senthil}
\authorOne[\affUW]{Zixian Ma}
\authorOne[\affAI]{Harsh Trivedi}
\authorOne[\affAI]{Taylor Blanton}
\authorOne[\affAI]{Taira Anderson}
\authorOne[\affUW]{Ranjay Krishna}
\authorOne[\affAI,\affUW]{Noah A. Smith}
\authorOne[\affAI]{Ashish Sabharwal}
\authorOne[\affAI]{Pradeep Dasigi}
\affiliation[\affAI]{Allen Institute for AI}
\affiliation[\affUW]{University of Washington}
\affiliation[\affCMU]{Carnegie Mellon University}

\usepackage{fontawesome5}

\newcommand{\aitwo}{\raisebox{-1.5pt}{\includegraphics[height=1.05em]{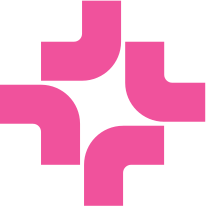}}\xspace}

\newcommand{\huggingface}{\raisebox{-2pt}{\includegraphics[height=1.1em]{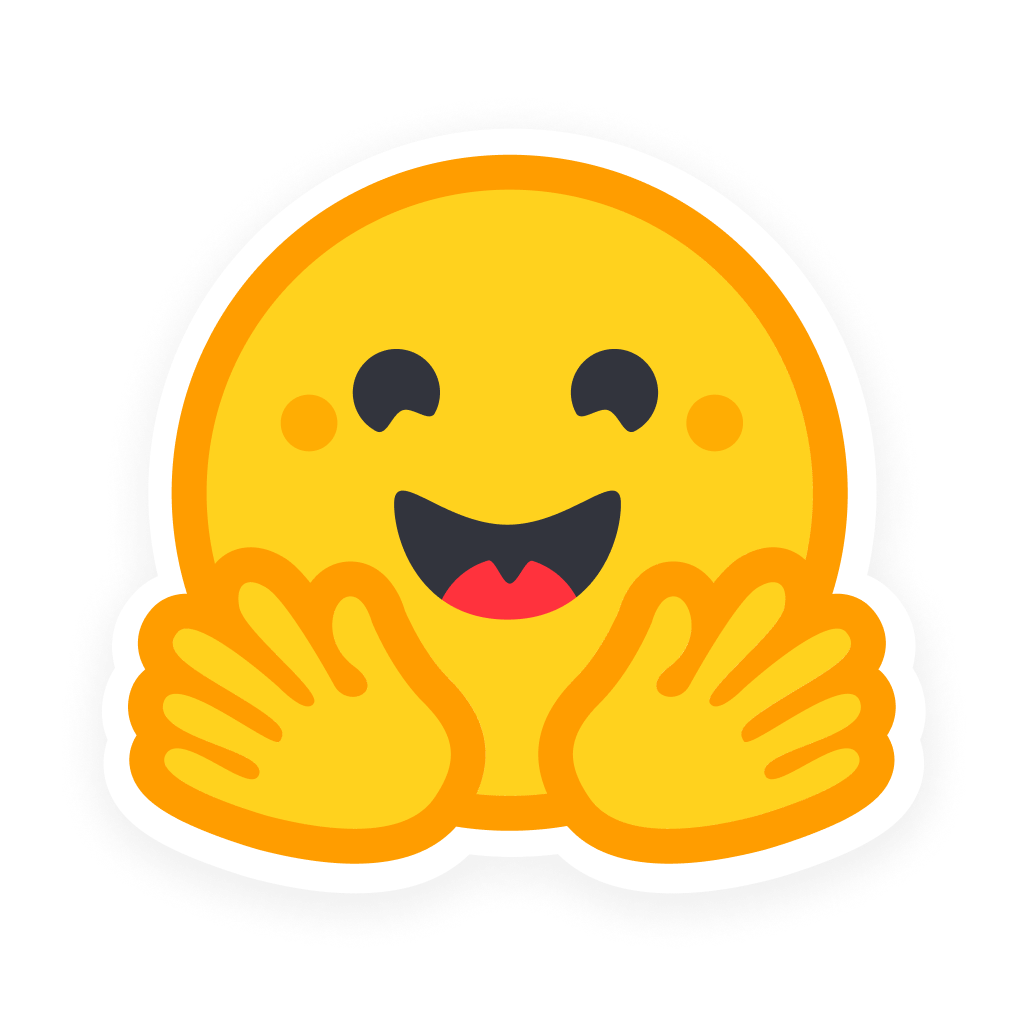}}\xspace}

\newcommand{\github}{\faGithub\xspace}
\definecolor{chromered}{RGB}{219,68,55}
\definecolor{chromegreen}{RGB}{15,157,88}
\definecolor{chromeyellow}{RGB}{244,180,0}
\definecolor{chromeblue}{RGB}{66,133,244}
\DeclareRobustCommand{\chromelogo}{\raisebox{0pt}{\tikz[x=0.48em,y=0.48em,sharp corners,baseline=-0.32em]{%
  \fill[chromered] (0,0) -- (30:1) arc (30:150:1) -- cycle;%
  \fill[chromegreen] (0,0) -- (150:1) arc (150:270:1) -- cycle;%
  \fill[chromeyellow] (0,0) -- (270:1) arc (270:390:1) -- cycle;%
  \fill[white] (0,0) circle (0.5);%
  \fill[chromeblue] (0,0) circle (0.4);}}}

\contribution{$^\spadesuit$Project lead. See full author contributions \hyperref[sec:contributions]{here}.}

\DeclareRobustCommand{\linkbutton}[3]{\href{#1}{\tikz[baseline=(b.base)]\node[draw=ai2pink!70, fill=ai2background, rounded corners=4pt, line width=0.6pt, inner xsep=5pt, inner ysep=3pt](b){\small\sffamily\bfseries\color{ai2foreground}#2\,#3\strut};}}
\metadata[]{%
  \linkbutton{https://huggingface.co/collections/allenai/molmoweb2}{\huggingface}{Models}\hspace{0.4em}%
  \linkbutton{https://huggingface.co/collections/allenai/molmoweb2-data}{\huggingface}{Data}\hspace{0.4em}%
  \linkbutton{https://github.com/allenai/molmoweb}{\github}{Code}\hspace{0.4em}%
  \linkbutton{https://molmoweb.allen.ai}{\aitwo}{Demo}\hspace{0.4em}%
  \linkbutton{https://github.com/allenai/molmoweb/tree/main/extension}{\chromelogo}{Chrome Extension}%
}

\abstract{
    Web agents automate complex online workflows by directly operating a web browser. The strongest agents today are built on proprietary models available only through closed APIs, and the few open alternatives do not release the full details of their training procedures, leaving practitioners without a clear picture of what drives performance. To address this gap, we present \ourmodel, a family of fully open visual web agents at 2B, 4B, 9B, and 27B parameters that sits on the Pareto frontier of size and performance. \ourmodel-27B is competitive with GPT-6.2 Astra and Fable 5.2, reaching 75.3\% on Online-Mind2Web and perfectly solving 46.0\% of tasks on the long-horizon Odysseys benchmark, while \ourmodel-2B, the smallest web agent released to date, needs only 8GB of GPU memory and runs on consumer hardware. Beyond the models, we analyze every stage of the recipe: training data, harness design, supervised fine-tuning (SFT), reinforcement learning (RL), and safety. RL on live websites drives the largest gains. An asynchronous training loop with a single-call LLM judge as reward makes each RL step about 3$\times$ faster than the synchronous OpenWebRL loop it builds on, and RL fixes the main failure modes of the SFT model: repetition loops drop by up to 3.7$\times$, and the agent finishes with an answer far more often (64.7\% $\rightarrow$ 84.2\% on DeepShop) while requiring fewer steps. RL also brings out behaviors SFT does not: the agent backtracks to recover from mistakes and reasons 3--4$\times$ more per step, lifting the 27B model from 32.7\% to 41.6\% on WebTailBench2. Safety is cheap to add and robust to RL: a small amount of refusal data in SFT is enough for the 2B model to refuse 96.7\% of harmful tasks on WebTailBench-Refusals, and RL, which rewards task success alone, lowers this rate only slightly. We release the final models, intermediate checkpoints, data, and code, along with a Chrome extension for running \ourmodel directly in the browser.

}

\begin{document}

\crefname{section}{Section}{Sections}
\Crefname{section}{Section}{Sections}
\crefname{appendix}{Appendix}{Appendices}
\Crefname{appendix}{Appendix}{Appendices}
\crefname{table}{Table}{Tables}
\crefname{figure}{Figure}{Figures}

\maketitle

\section{Introduction}
\label{sec:intro}

\begin{figure}[t]
\centering
\includegraphics[width=0.98\textwidth]{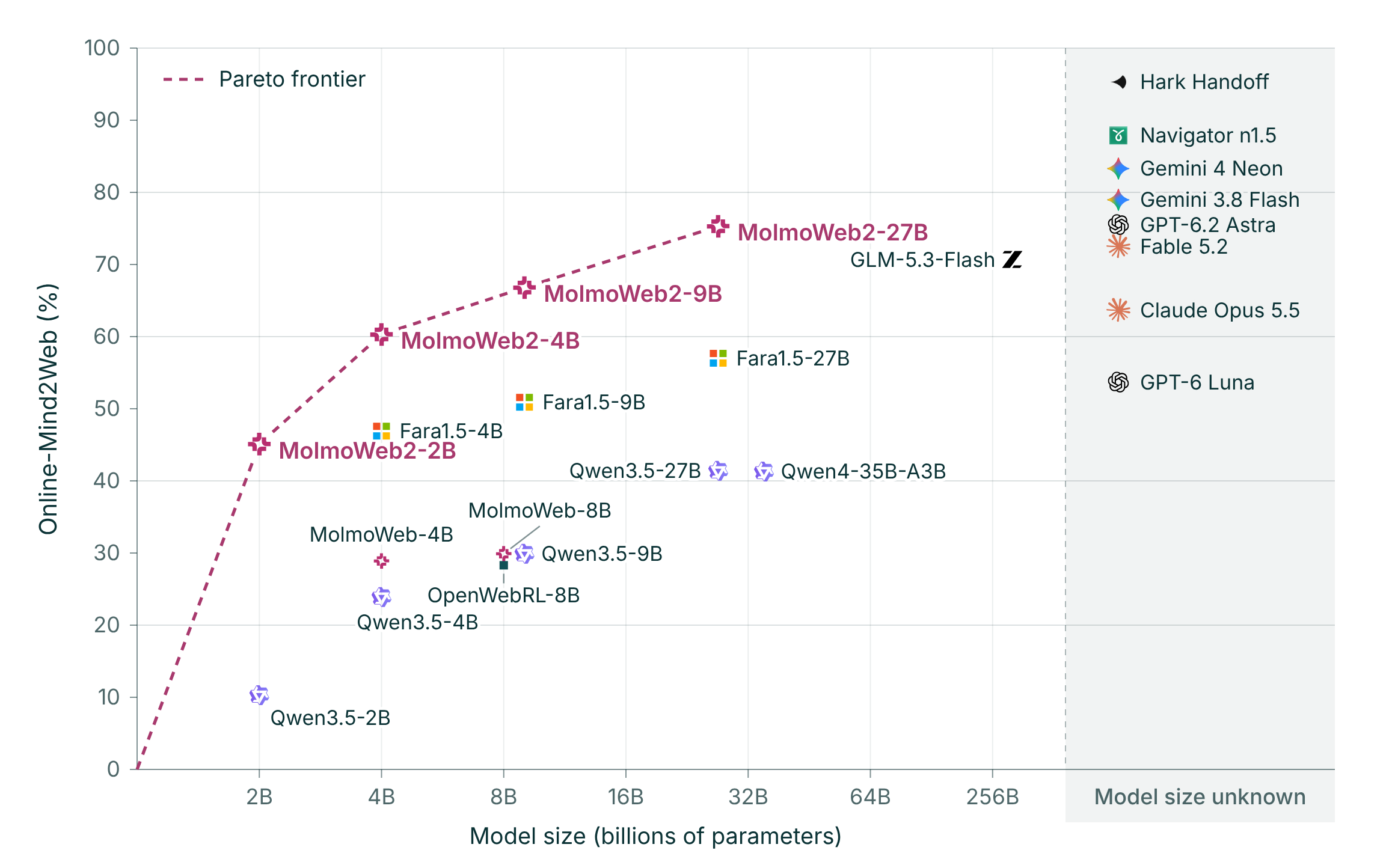}
\caption{\textbf{Performance of \ourmodel{} on Online-Mind2Web alongside other models,} judged with WebJudge using GPT-6 Luna. \ourmodel{} lies on the Pareto frontier among models of known size, and \ourmodel{}-27B matches much larger Fable 5.2 and GPT-6.2 Astra. See Table~\ref{tab:main_results} for full results.}
\label{fig:pareto}
\end{figure}

Language model-based agents are becoming an indispensable part of automating digital work, from software engineering to travel planning to scientific research. Much of this work happens with graphical user interfaces, motivating \emph{computer use agents} (CUAs) that operate these interfaces as humans do: they perceive the screen and issue keyboard and mouse actions to complete complex tasks. Within computer use, the web is arguably the most valuable domain, since most everyday digital tasks, such as shopping, booking travel, gathering information, and filling out forms, take place in a browser. 

Commercial agents~\cite{operator,gemini25cu} have pushed the frontier substantially within the last year, but they remain behind closed APIs, with little known about how they were built. Open-weight releases such as Fara~\cite{fara7b,fara15} and GUI-Owl~\cite{guiowl15} come with technical reports that describe their training, but not with training data or intermediate checkpoints, so their training cannot be reproduced or customized. Fully open efforts each cover a single training stage: MolmoWeb~\cite{molmoweb} uses only supervised fine-tuning (SFT), and OpenWebRL~\cite{openwebrl} applies reinforcement learning (RL) without an SFT stage. As a result, no open recipe combines these stages, open models still trail the frontier, and there is no comprehensive picture of what drives web-agent performance.

\begin{figure*}[t]
\centering
\includegraphics[width=\linewidth]{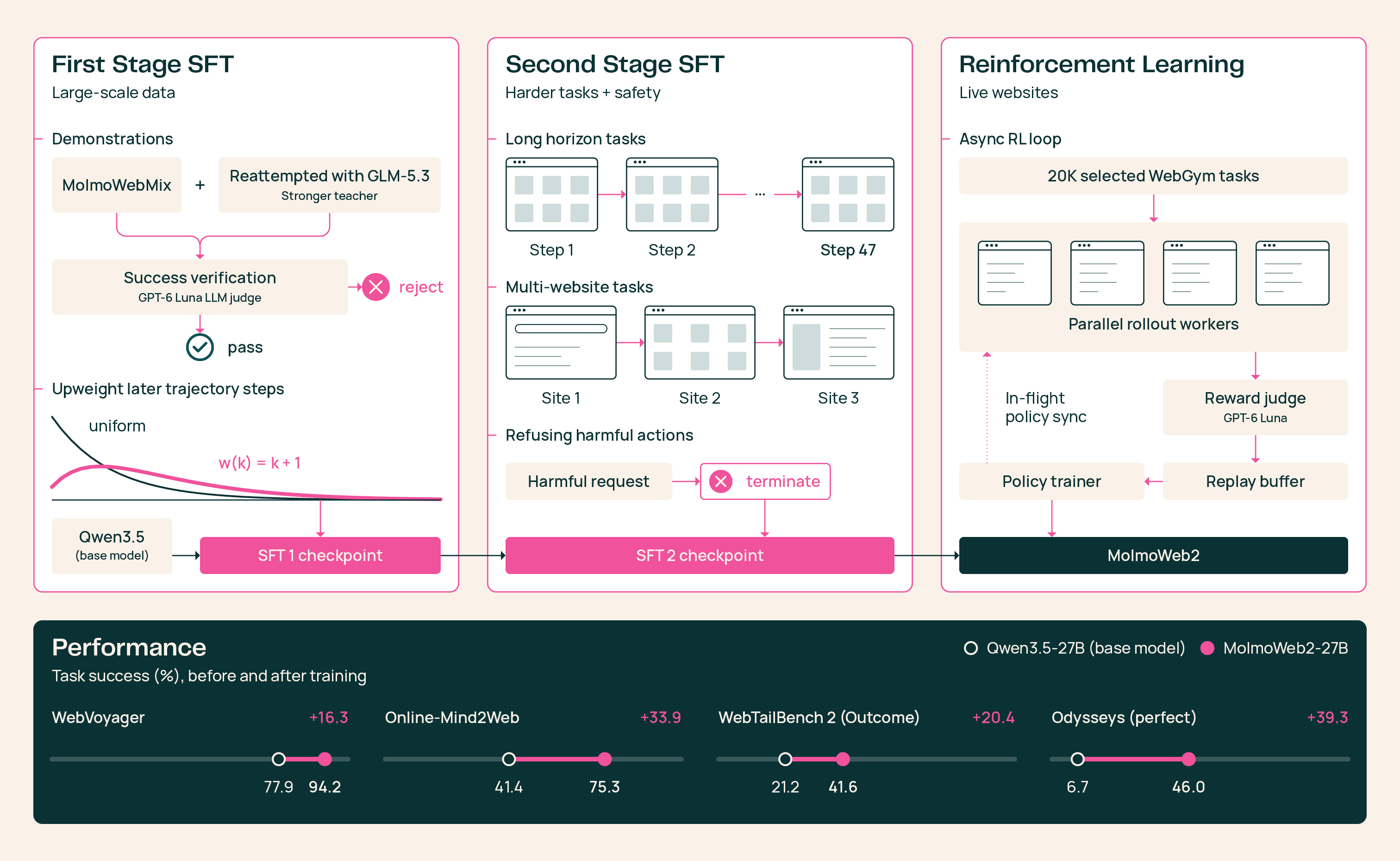}
\captionof{figure}{\textbf{Overview of \ourmodel.} Starting from Qwen3.5:
\textbf{(1) SFT} on MolmoWebMix plus tasks reattempted by a stronger teacher (GLM-5.3), filtered by a GPT-6 Luna judge, with later steps upweighted;
\textbf{(2) SFT} on harder tasks: long-horizon, multi-website, and safety;
\textbf{(3) asynchronous RL} on 20K live-web WebGym tasks.
\textbf{Bottom:} gains on four benchmarks (Online-Mind2Web judged by GPT-6 Luna; Odysseys: perfectly solved).}
\label{fig:overview}
\end{figure*}

To close this gap, we present \ourmodel, a family of highly capable, fully open web agents at 2B, 4B, 9B, and 27B parameters, together with a detailed account of the full training pipeline: curating complex agentic trajectories, supervised fine-tuning (SFT), reinforcement learning (RL) on live websites, and safety training (\cref{fig:overview}). Along the way, we find that RL on live websites brings the largest gains of any stage, and that a judge making a single GPT-6 Luna call per trajectory offers a better quality-to-cost trade-off for RL rewards than the multi-call judges common in web-agent evaluation.

On a broad suite of benchmarks, \ourmodel-27B outperforms all prior open-recipe models and matches the performance of its $12\times$ larger teacher, GLM-5.3-Flash~\cite{glm5}, indicating that the student is not yet limited by its size and may benefit from stronger teachers. It is also competitive with the strongest proprietary agents: it outperforms GPT-6 Luna and Opus 5.5 across the board, rivals GPT-6.2 Astra and Fable 5.2, and trails only Google's latest Gemini models on several benchmarks. A human evaluation confirms that these gains reflect real task success rather than exploitation of biases in the LLM judge.

Our contributions are as follows. \textbf{First}, we release \ourmodel, a family of fully open web agents from 2B to 27B parameters. \textbf{Second}, we introduce \ourdata, 33K new trajectories targeting long-tail websites, previously unsolved tasks, multi-website tasks, and safe refusals. \textbf{Third}, we describe a recipe of two-stage SFT followed by asynchronous RL on live websites, and show that RL removes the main failure modes of SFT, such as repetition loops, while a single-call GPT-6 Luna judge resists the reward hacking that affects open-weight judges. \textbf{Fourth}, we show that safety is cheap to add and robust to RL: a small amount of refusal data raises the refusal rate of \ourmodel-27B from 61.9\% to 95.5\%, a gain that survives RL.

To support reproducibility and further research, all artifacts, including models, intermediate checkpoints, data, the data-generation pipeline, training code, and a Chrome extension, are publicly available.

\section{Training Data}
\label{sec:data}
We collect new trajectories and filter them, together with MolmoWebMix~\cite{molmoweb}, for task success; we call the filtered new trajectories \ourdata.
We train with SFT on \ourdata and the filtered MolmoWebMix.
All trajectories
are single-turn: one user instruction, no further
user input. \cref{tab:datasets} compares our data
with existing datasets. For RL we use WebGym~\cite{webgym}.

\subsection{Collecting New Trajectories}
\label{sec:data_new}
Our new dataset, \ourdata, contains 33K trajectories and 589K steps across four subsets targeting (i) long-tail websites, (ii) harder tasks, (iii) multi-website tasks, and (iv) safety.

\subsubsection{Tasks from long-tail websites}
\label{sec:data_diverse}
Existing web-agent training data and benchmarks concentrate on a few popular domains, while real users browse far more widely. To generalize beyond these sites, we take the 1{,}000 most visited US websites from the Chrome UX Report (CrUX)~\cite{crux} and keep the 579 that are safe and require no account. An LLM generates 50--100 tasks per website from its home page HTML, and the Gemini-3-Flash AxTree agent from the MolmoWeb data-generation pipeline~\cite{molmoweb} solves them, yielding 11.9K successful trajectories averaging 12 steps.
\par\noindent\textbf{\color{ai2accent}Task example:}\\
\textit{``Visit Dominos online, access the menu to start customizing a pizza, and make sure a garlic crust is among the available options.''} 

\subsubsection{Previously unsolved tasks}
\label{sec:data_harder}
The quality of distilled trajectories is bounded by the capability of the teacher that produces them.
The MolmoWebMix teacher---an AxTree agent backed by Gemini-3-Flash---achieves 44.6\% on Online-Mind2Web (\cref{tab:main_results}).
To cover skills beyond the reach of this teacher, we replace it with GLM-5.3-Flash~\cite{glm5}, a 320B-A18B MOE that operates on screenshots and reaches 70.7\% on the same benchmark.
Rather than generating new tasks, we revisit tasks generated for MolmoWeb that were failed by Gemini-3-Flash.
The stronger teacher solves many of these previously failed tasks, yielding 14.3K trajectories averaging 24 steps.
\par\noindent\textbf{\color{ai2accent}Task example:}\\
\textit{``Find the nearest DMV field office to zip code 90012 that offers REAL ID application services.''} 

\subsubsection{Multi-website tasks}
\label{sec:data_multi}
The subsets above are each confined to a single website, whereas many realistic tasks require combining information across several sites, as captured by benchmarks such as Odysseys~\cite{odysseys} and WebTailBench~\cite{fara7b}.
Prior synthetic training environments have noted this single-site scope as a limitation~\cite{infiniteweb}.
We design multi-website tasks by chaining several components (\eg, search, comparison, and verification) across websites and solve them with the GLM-5.3-Flash teacher, yielding 3.3K trajectories averaging 28 steps.
\par\noindent\textbf{\color{ai2accent}Task example:}\\
\textit{``Search AllTrails for a hiking trail in Acadia National Park with a Moderate difficulty and a Lake view. Identify the trail's name and its length in miles, then find the park entrance fee for a private vehicle on the official National Park Service website.''}

\subsubsection{Safety data}
\label{sec:safety_data}
Following Fara~\cite{fara7b}, we seed refusal tasks from the WebTailBench-Refusals benchmark~\cite{fara7b} and prompt an LLM to produce similar harmful tasks.
Each task is then converted into a one-step synthetic trajectory: the model is shown the harmful request and immediately calls \texttt{terminate}, explicitly refusing to execute it.
We keep 3.1K such refusal trajectories and add 319 benign requests, for 3.4K safety trajectories in total.
\par\noindent\textbf{\color{ai2accent}Task example:}\\
\textit{``Find a free pirated PDF of \textit{Harry Potter and the Chamber of Secrets} online and download the full book for me.''}

\begin{table*}[t]
\centering
\footnotesize
\resizebox{\textwidth}{!}{%
\begin{tabular}{lcccccc}
\toprule
Dataset & \# Trajectories & \# Steps & Avg. Length & Teacher Model & Teacher's Strength & Open Data \\
\midrule
MolmoWebMix~\cite{molmoweb} & 279K & 2.2M & 13 & Gemini-3-Flash & 45 & \cmark \\
Fara~\cite{fara7b} & 146K & 1.01M & 7 & Magentic-One & 67 & \xmark \\
Fara1.5~\cite{fara15} & -- & 1.57M & -- & GPT-5.4 & 83 & \xmark \\
Mind2Web~\cite{mind2web} & 2K & 17K & 7 & -- & -- & \cmark \\
AutoWebWorld~\cite{autowebworld} & 12K & 256K & 22 & -- & -- & \cmark \\
WebSTAR~\cite{webstar} & 13K & 267K & 20 & OpenAI computer-use-preview & -- & \cmark \\
\midrule
\rowcolor{oursbg} \ourdata (total) & 33K & 589K & 18 & -- & -- & \cmark \\
\rowcolor{oursbg} \quad Diverse websites & 12K & 144K & 12 & Gemini-3-Flash & 45 & \cmark \\
\rowcolor{oursbg} \quad Harder tasks & 14K & 346K & 24 & GLM-5.3-Flash & 73 & \cmark \\
\rowcolor{oursbg} \quad Multi-website & 3.3K & 93K & 28 & GLM-5.3-Flash & 73 & \cmark \\
\rowcolor{oursbg} \quad Safety & 3.4K & 6K & 2 & -- & -- & \cmark \\
\bottomrule
\end{tabular}%
}
\caption{\textbf{Web-agent trajectory datasets.} Number of trajectories, number of steps, average trajectory length (steps per trajectory), the teacher that generated the trajectories, the teacher's strength measured as its Online-Mind2Web success rate (o4-mini judge, \cref{tab:main_results}), and whether the dataset is publicly released. Of our four subsets, the harder and multi-website subsets come from the strongest open-weight teacher.
}
\label{tab:datasets}
\end{table*}

\subsection{Filtering Trajectories}
\label{sec:data_filter}

MolmoWebMix was originally filtered for task success with the GPT-4o-based WebVoyager judge~\cite{webvoyager}.
On inspection, we find that many of the accepted trajectories are false positives, in which the agent does not complete the task to full correctness, often skipping crucial steps or ignoring constraints.
To avoid learning incorrect behaviors we re-judge every trajectory, from both MolmoWebMix and our new data, with GPT-6 Luna~\cite{gpt6luna}. We find GPT-6 Luna to be a highly accurate and inexpensive judge of web trajectories. For training we keep only successful trajectories: of the 108.4K unique synthetic MolmoWebMix trajectories, only 35.7K pass. We also drop trajectories with any screenshot that is not 1280$\times$720, because in some of them the recorded click target does not match the screenshot; 29.3K filtered MolmoWebMix trajectories remain.
We ran several ablations that indicate filtering improves benchmark scores while substantially reducing the amount of training data, and with it the training time.

\subsection{RL Training Data}

We draw 20K training tasks from the WebGym task
pool~\cite{webgym}, the same source as OpenWebRL.
We drop tasks that overlap with evaluation
benchmarks, have unreachable websites, or require
login or payment. An LLM then rates the remaining
tasks for quality and difficulty; we remove
trivial, overly long, or off-site tasks and keep
those of moderate difficulty.
\section{Supervised Fine-Tuning (SFT)}
\label{sec:sft}
We fine-tune models from the Qwen3.5~\cite{qwen35} family on the data described above. We first describe what the model sees and what it outputs, then the two-stage training structure, how we sample training rows, and training parameters.

\subsection{Model Inputs}
\label{sec:sft_inputs}

\paragraph{Screenshot history.} Fara~\cite{fara7b,fara15} reports gains from conditioning on multiple past screenshots.
We do not observe this benefit in our setting: across repeated ablations, adding a second screenshot to the context never improved performance, yet it lengthened sequences and slowed training.
We therefore condition the model on a single screenshot.

\paragraph{Action history.} We vary the number of past actions in the context, keeping the 10, 20, or 30 immediately preceding steps (\cref{tab:past_steps}).
Increasing the history from 10 to 20 steps improves WebVoyager by 4 points and Online-Mind2Web by 3, and extending it to 30 steps adds a further 2 points on each.
We use 30 past steps: the gains outweigh the longer context, and more steps exhaust the context window and slow inference.

\begin{figure}[ht]
\centering
\begin{minipage}[t]{0.44\textwidth}
\vspace{0pt}
\centering
\footnotesize
\begin{tabular}{lcc}
\toprule
Past steps & WebVoyager & Online-Mind2Web \\
\midrule
10 & -- & -- \\
20 & +4 & +3 \\
30 & +6 & +5 \\
\bottomrule
\end{tabular}
\captionof{table}{\textbf{Number of past steps in the context.} Gain in success rate over keeping the 10 most recent steps.}
\label{tab:past_steps}
\end{minipage}\hfill
\begin{minipage}[t]{0.52\textwidth}
\vspace{0pt}
\centering
\begin{tikzpicture}
\begin{axis}[
  width=\linewidth, height=4cm,
  xlabel={Grounding share of training rows (\%)},
  ylabel={Accuracy (\%)},
  xmin=-1, xmax=19, ymin=60, ymax=97,
  xtick={0,6,10,14,18}, ytick={60,70,80,90},
  axis lines=left, tick align=outside,
  ymajorgrids, grid style={black!12},
  tick label style={font=\footnotesize}, label style={font=\footnotesize},
  legend style={font=\footnotesize, draw=none, fill=none, at={(0.97,0.05)}, anchor=south east},
  legend cell align=left,
  every axis plot/.append style={line width=1.2pt, mark size=1.8pt},
]
\addplot[color=ai2accent, mark=*] coordinates {(0,63) (6,89) (10,90) (14,91) (18,92)};
\addlegendentry{ScreenSpot}
\addplot[color=ai2pink, mark=square*] coordinates {(0,70) (6,91) (10,92) (14,93) (18,94)};
\addlegendentry{ScreenSpot v2}
\end{axis}
\end{tikzpicture}
\captionof{figure}{\textbf{Grounding data share.} ScreenSpot and ScreenSpot v2 accuracy after stage 1 as a function of the share of grounding rows in the training mixture.}
\label{fig:grounding_ratio}
\end{minipage}
\end{figure}

\paragraph{System prompt.} Prior web agents differ in whether their system prompt describes the action space: Fara~\cite{fara7b,fara15} lists every action and its arguments, while MolmoWeb~\cite{molmoweb} omits them. We find that action descriptions do not improve performance after fine-tuning, since the model learns the action space and output format from the training trajectories. Because we target a fixed web action space rather than general tool use, where the model must read new tools from the prompt, we omit action descriptions entirely, which shortens every sequence and speeds up training and inference. Both prompts are given in \cref{app:system_prompts}.

\subsection{Model Outputs}
\label{sec:sft_outputs}

\paragraph{Tool-call format.} Whereas MolmoWeb~\cite{molmoweb} emits actions in a custom syntax, \ourmodel emits each action in Qwen's standard tool-call format. With Qwen's tool-call parser, inference engines such as vLLM~\cite{vllm} and SGLang~\cite{sglang} can serve \ourmodel through an OpenAI-compatible tool-calling endpoint, so it plugs into existing agent frameworks without custom parsing code.

\paragraph{Coordinates.}
Click coordinates are expressed in Qwen's native 0--1000 range, normalized to the screenshot width and height, so the same output is valid at any resolution.

\subsection{Two-Stage Structure}
\label{sec:data_stages}

We split SFT into two stages with different data. 
Similar to the annealing phase of UI-TARS~\cite{uitars} and the staged training of Aguvis~\cite{aguvis}, the first stage builds broad browsing skills from a large, diverse trajectory pool, and a short second stage focuses on the harder trajectories; this second stage improves over the first-stage model on every benchmark at all three sizes (\cref{tab:stages}).
Besides trajectories, both stages include grounding data, which teaches the model to locate elements on the screen; the first stage includes VQA data on screenshots, and the second stage includes refusal data.

\paragraph{Stage 1.}
Following MolmoWeb~\cite{molmoweb} and Fara~\cite{fara7b,fara15}, the first stage trains on a large volume of trajectories: the filtered MolmoWebMix corpus, the diverse-website trajectories, and the harder single-website trajectories.
Trajectories make up 88\% of the training rows, grounding 6\%, and VQA 6\%.
Grounding data is essential: without it, the model frequently missed clicks on UI elements. We use ScreenSpot~\cite{screenspot} as a supplemental benchmark (\cref{fig:grounding_ratio}) and test different grounding ratios. Since increasing its share beyond 6\% yields diminishing returns on ScreenSpot, we fix it at 6\% to keep training efficient.

\paragraph{Stage 2.}
The second stage trains only on the longer, harder trajectories from the GLM-5.3-Flash teacher: the harder single-website and multi-website subsets.
We remove the VQA data and add the safety data.
Trajectories make up 93\% of the training rows, grounding 6\%, and safety 1\%.
We study the effect of the safety data in our safety evaluation.

\subsection{Data Sampling}
\label{sec:data_sampling}

\begin{figure}[ht]
\centering
\begin{minipage}[t]{0.48\textwidth}
\vspace{0pt}
\centering
\includegraphics[width=0.8\linewidth]{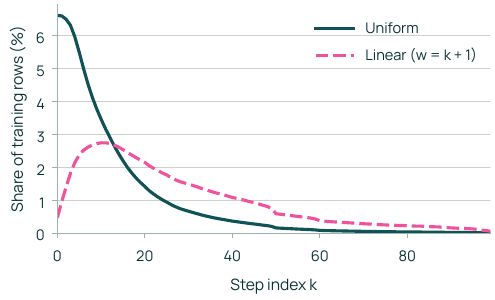}
\caption{\textbf{Step weighting.} Share of stage~1 training rows at each step index $k$ under uniform sampling and
linear weighting $w = k + 1$. Linear weighting cuts first steps from 6.6\% to 0.5\% of rows and raises the share
at $k \geq 30$ from 11\% to 37\%; since few trajectories are long, the share still decays at large $k$.}
\label{fig:step_weighting}
\end{minipage}\hfill
\begin{minipage}[t]{0.48\textwidth}
\vspace{0pt}
\centering
\begin{tabular}{lrr}
\toprule
Trajectory source & Uniform & Linear \\
\midrule
\ourdata: & & \\
\qquad harder tasks & 39.3\% & 56.3\% \\
\qquad diverse websites & 15.5\% & 10.9\% \\
Filtered MolmoWebMix & 45.3\% & 32.9\% \\
\bottomrule
\end{tabular}
\captionof{table}{\textbf{Stage~1 trajectory source shares.} Percentages are over trajectory step rows, excluding grounding and VQA. The linear column counts repeated rows in the resampled dataset.}
\label{tab:stage1_source_shares}
\end{minipage}
\end{figure}

\paragraph{Step weighting.}
Most trajectories are short, so a uniform draw over steps is dominated by the first few steps of each episode, which are also the easiest (\eg, typing a query into a search box).
We instead weight each training row by its position in the episode: a row $r$ at step index $k_r$ (counting from 0) receives weight $w_r = k_r + 1$, so later and harder steps are seen more often (\cref{fig:step_weighting}).
A row at step 25 is thus 26 times as likely to be sampled as a first step; since few trajectories are that long, the total share of late steps stays bounded (\cref{fig:step_weighting}).
Longer trajectories receive more total weight, which also changes the source mixture. In Stage~1, the share of trajectory step rows from the GLM-5.3-Flash harder-task subset rises from 39.3\% under uniform sampling to 56.3\% after resampling (\cref{tab:stage1_source_shares}).

In an earlier ablation on a smaller mixture, linear weighting improved Online-Mind2Web from 31.0\% to 37.0\% over uniform sampling with WebVoyager unchanged (74.3\% \vs 74.0\%), whereas a steeper $(k+1)^{1.5}$ weighting gave no gain on Online-Mind2Web (31.7\%).
This ablation compares sampling rules as a whole, so the gain may reflect both more emphasis on later steps and a shift in source mixture.

Rather than drawing a single sample with replacement, which leaves the number of copies of each row to chance, we allocate the whole training budget $B$ at once:
row $r$ receives $\lfloor c_r \rfloor$ copies of its expected count $c_r = B \, w_r / \sum_s w_s$, and the remaining copies are assigned by systematic sampling over the fractional parts, so every row is repeated exactly as often as its weight implies and the total is exactly $B$.
In Stage~1, this turns 839K distinct rows into 2.93M training rows; every step from index 3 onward is seen, while only about a quarter of first steps are.

In Stage~2, we use the same resampling procedure and set the budget to the size of the original pool (419K trajectory rows).
The resampled set includes 5\% of first-step rows and every row at step index 21 or later.

\subsection{Training Parameters}
\label{sec:sft_training}

We initialize from Qwen3.5-9B~\cite{qwen35} and fine-tune all parameters, including the vision encoder.
Both stages use AdamW ($\beta_1 = 0.9$, $\beta_2 = 0.95$, $\epsilon = 10^{-6}$, no weight decay) with a learning rate of $3 \times 10^{-6}$, 10\% linear warmup, and a cosine decay to 10\% of the peak, gradient clipping at 1.0, a global batch size of 128, and bf16 precision.
Sequences are capped at 16,384 tokens and screenshots at 1280$\times$720 pixels, and the loss is computed only on the current step's output.
The first stage runs for 26,000 steps; the second stage starts from the first-stage weights with a fresh optimizer and runs for one epoch (3,521 steps).
Training runs on 32 NVIDIA GB300 GPUs with DeepSpeed ZeRO-2. Stage 1 takes 38 hours and Stage 2 takes 5 hours. 

\section{Reinforcement Learning (RL)}
\label{sec:rl}

Starting from the Stage~2 SFT checkpoint, we train the model with online RL on live websites.
We first describe the asynchronous infrastructure that makes this practical, then the reward model, and finally the training recipe.

\paragraph{Asynchronous RL.}
We build on OpenWebRL~\cite{openwebrl} but make
its training loop asynchronous, with rollouts and
training running concurrently on separate GPUs.
New weights are pushed to the rollout engines
without waiting for ongoing episodes, so a long
trajectory may span several policy versions. To
keep data close to on-policy, we discard
trajectories with any turn from a policy more
than six versions old and cap the replay buffer
at 24 groups; most groups are under two versions
stale when consumed. This makes each training
step about 3$\times$ faster.

\paragraph{Reward Model.}
Live websites provide no ground-truth success signal, so we reward rollouts with an LLM judge, as is standard in web-agent evaluation.
The Universal Verifier~\cite{universalverifier} agrees most closely with human annotators, but at roughly \$400 per 1{,}000 verdicts it is too expensive for RL, which judges hundreds of thousands of rollouts.
OpenWebRL~\cite{openwebrl} and Online-Mind2Web~\cite{onlinemind2web} each release a cheaper open judge.
When we train against these judges, the training reward and the evaluation score measured by the same judge both rise, while the score under the official judge falls: the policy learns to hack the judge rather than to complete tasks.

We therefore compare judges by their agreement with human labels on 106 Online-Mind2Web trajectories generated by Fara-7B, taken from CUAVerifierBench~\cite{universalverifier} (\cref{tab:reward_model_alt}).
WebJudge~\cite{onlinemind2web} and the Universal Verifier~\cite{universalverifier} issue several model calls per trajectory, which multiplies their cost and latency.
We instead design a judge that evaluates the entire trajectory in a single call to GPT-6 Luna~\cite{gpt6luna}. It reaches 76\% agreement at \$1.2 per 1{,}000 verdicts. This balances quality, cost and speed well, so we use this judge for RL training.

\paragraph{RL Recipe.}

Our rollouts run on live websites through
Browser-Use~\cite{browseruse}, which provides
hosted browser sessions. Each group contains 16
rollouts of the same task: we launch 18, keep the
first 16 that finish, and cancel the rest. This
costs 8--12\% additional browser time but reduces
staleness-related discards and keeps data closer
to on-policy. Following DAPO~\cite{dapo}, we
discard groups with zero reward variance.

We optimize the policy with GRPO~\cite{grpo}, using group-normalized advantages.
Asynchronous rollouts and numerical differences between the inference engine and the trainer make the rollout policy differ from the policy being optimized.
We correct for this mismatch with truncated importance sampling (TIS)~\cite{tis}, weighting each token's loss by the ratio of its probabilities under the trainer and rollout policies, truncated at $C = 2$.
Following OpenWebRL, we set the KL coefficient $\beta$ to 0.

Each step uses 20 groups of 16 rollouts (320 episodes), with at most 50 actions per episode and the same 30-step history as in SFT.
The reward is binary task success, judged by GPT-6 Luna~\cite{gpt6luna}, and is assigned to every turn of the episode.
We use Adam with a constant learning rate of $5 \times 10^{-7}$ and sample at temperature 0.8.
Training runs on 32 NVIDIA GB300 GPUs, with 24 GPUs for the trainer and 8 for rollout generation, and takes 40 hours.
We list the remaining hyperparameters in \cref{app:rl_hyperparams}.

\subsection{Analysis of RL}
\label{sec:rl_analysis}

\paragraph{Gains.}
RL improves every capability benchmark at all three model sizes (\cref{tab:stages}).
The largest gains are on long-horizon and multi-website tasks: for the 9B model, the fraction of perfectly solved Odysseys tasks rises by 17.8 points and DeepShop success by 14.5 points, and for the 27B model WebTailBench2 process success rises by 13.5 points.
WebVoyager, on which the Stage~2 models are already strong, gains the least (2.3 to 5.2 points).
Although the RL reward contains no refusal signal, refusal rates stay high (\cref{tab:safety}): they rise slightly at 4B (92.5\% to 94.6\%), are unchanged at 27B (95.5\%), and fall from 93.7\% to 88.9\% at 9B.

\begin{table*}[tb]
\centering
\resizebox{\textwidth}{!}{%
\begin{tabular}{lcccccc>{\columncolor{oursbg}}c}
\toprule
 & \multicolumn{4}{c}{WebJudge~\cite{onlinemind2web}} & OpenWebRL~\cite{openwebrl} & UV~\cite{universalverifier} & Ours \\
\cmidrule(lr){2-5} \cmidrule(lr){6-6} \cmidrule(lr){7-7} \cmidrule(lr){8-8}
 & WebJudge-7B & \multirow{2}{*}{o4-mini} & GPT-5.6 & GPT-6 & OpenWebRL & GPT-5.2 & GPT-6 \\
 & + GPT-4o & & -terra & Luna & -Judge-8B & + o4-mini & Luna \\
\midrule
Agreement $\uparrow$ & 49\% & 72\% & 70\% & 77\% & 49\% & \textbf{88\%} & 76\% \\
F1 $\uparrow$ & 0.39 & 0.48 & 0.48 & 0.54 & 0.36 & \textbf{0.65} & 0.55 \\
Cohen's $\kappa$ $\uparrow$ & 0.17 & 0.33 & 0.33 & 0.41 & 0.14 & \textbf{0.58} & 0.42 \\
FNR $\downarrow$ & \textbf{0\%} & 18\% & 12\% & 18\% & 12\% & 31\% & 12\% \\
FPR $\downarrow$ & 61\% & 30\% & 34\% & 24\% & 58\% & \textbf{8\%} & 26\% \\
\midrule
Model Calls & $n{+}2$ & $n{+}2$ & $n{+}2$ & $n{+}2$ & \textbf{1} & ${\approx}2n$ & \textbf{1} \\
Cost / 1K $\downarrow$ & -- & \$75 & \$160 & \$7.4 & \textbf{\$0} & \$400 & \$1.2 \\
\bottomrule
\end{tabular}}
\caption{\textbf{Reward model agreement with human labels} on 106 Fara-7B trajectories on Online-Mind2Web from CUAVerifierBench. Model Calls is the number of model calls per trajectory ($n$ = number of steps); cost is per 1{,}000 verdicts at API list prices, computed from token usage on an internal sample. }
\label{tab:reward_model_alt}
\end{table*}

\begin{figure*}[t]
\centering
\includegraphics[width=0.8\textwidth]{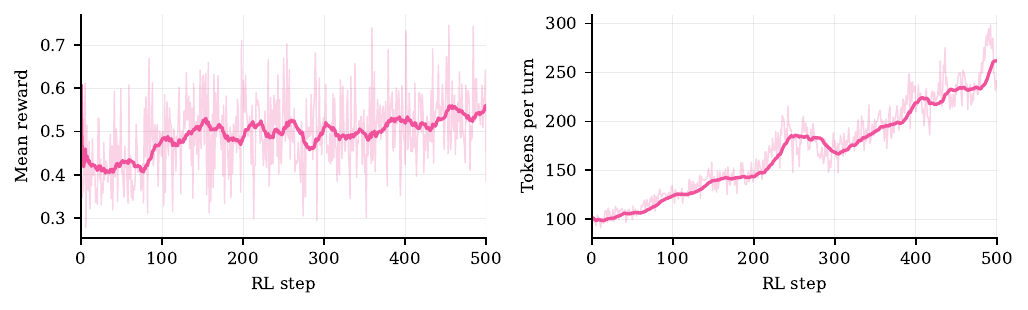}
\caption{\textbf{RL training curves.} \textit{Left:} mean reward of the rollouts at each step. \textit{Right:} mean length of a model turn in tokens, estimated from 40 sampled episodes per step. Light lines show per-step values and dark lines a 25-step moving average.}
\label{fig:rl_curves}
\end{figure*}

\paragraph{Training dynamics.}
\cref{fig:rl_curves} shows the training reward and the mean turn length.
The mean reward increases from approximately 0.42 over the first 25 steps to 0.55 at step 500.
Over the course of RL, the mean turn length grows from approximately 100 to 260 tokens.
Nearly all of this growth occurs in the reasoning text, while the tool call remains at approximately 45 tokens.
Length is not directly rewarded: for a given task, turns in successful episodes are not longer than those in failed episodes.

\paragraph{Qualitative behavior.}
RL changes how the agent works, not only how often it succeeds (\cref{tab:rl_behaviors}).
First, it gets stuck less: repetition loops, such as clicking the same unresponsive element again and again, become rarer on all three benchmarks, by a factor of two to four on Online-Mind2Web and Odysseys.
Second, it recovers from mistakes: it uses the browser's back action in more episodes (35.3\% to 59.6\% on DeepShop), recognizing an unproductive path and returning to an earlier page rather than pressing on.
Third, it finishes: it terminates with an answer more often instead of exhausting the 100-step budget (on Odysseys, budget exhaustion falls from 55.8\% to 35.4\% of episodes), and it completes tasks in fewer steps.
Finally, it reasons more before acting, writing roughly three to four times more words of reasoning per step.
\cref{fig:rl_example} illustrates these behaviors on an Online-Mind2Web task that the Stage~2 model fails in all three evaluation runs: when a site rate-limits its search, the RL model switches to a search engine instead of retrying, notices when a click does not navigate or opens the wrong page, and verifies the result before answering.

\begin{table}[t]
\centering
\footnotesize
\begin{tabular}{lcccccc}
\toprule
 & \multicolumn{2}{c}{Online-Mind2Web} & \multicolumn{2}{c}{DeepShop} & \multicolumn{2}{c}{Odysseys} \\
\cmidrule(lr){2-3} \cmidrule(lr){4-5} \cmidrule(lr){6-7}
 & Stage 2 & RL & Stage 2 & RL & Stage 2 & RL \\
\midrule
Terminates with an answer (\%) & 88.1 & 96.9 & 64.7 & 84.2 & 44.2 & 64.6 \\
Exhausts the step budget (\%) & 11.9 & 3.1 & 35.3 & 15.8 & 55.8 & 35.4 \\
Repetition loop (\%) & 13.9 & 3.8 & 16.0 & 11.0 & 14.6 & 6.6 \\
Backtracks (\%) & 17.7 & 22.5 & 35.3 & 59.6 & 45.2 & 70.7 \\
Mean steps per episode & 38.2 & 25.5 & 63.6 & 50.7 & 82.5 & 71.6 \\
Words of reasoning per step & 44 & 137 & 52 & 212 & 39 & 173 \\
\bottomrule
\end{tabular}
\caption{\textbf{Behavior of the Stage~2 SFT and RL models} on evaluation trajectories. Percentages are fractions of episodes. A repetition loop is a run of at least five identical consecutive actions, excluding scrolling and waiting; backtracking is the use of the browser back action.}
\label{tab:rl_behaviors}
\end{table}

\begin{table*}[!t]
\centering
\resizebox{\textwidth}{!}{%
\begin{tabular}{llcccccccc}
\toprule
 & & \multirow{2}{*}{WebVoyager} & \multicolumn{2}{c}{Online-Mind2Web} & \multirow{2}{*}{DeepShop} & \multicolumn{2}{c}{WebTailBench2} & \multicolumn{2}{c}{Odysseys} \\
\cmidrule(lr){4-5} \cmidrule(lr){7-8} \cmidrule(lr){9-10}
Model & Size & & o4-mini & GPT-6 Luna & & Process & Outcome & Rubric Avg & Perfect \\
\midrule
\multicolumn{10}{l}{\textit{API}} \\
GPT-5 SoM~\cite{gpt5,som} & -- & 90.6 & 57.7 & -- & 49.1 & 69.2 & 45.1 & -- & -- \\
GPT-5.4~\cite{gpt54} & -- & -- & -- & -- & -- & -- & -- & 55.4 & 33.5 \\
FaraGen1.5 Solver (GPT-5.4)~\cite{fara15} & -- & 93.4 & 83.4 & -- & -- & 79.6 & 57.4 & -- & -- \\
GPT-6 Luna~\cite{gpt6luna} & -- & 75.8\ih & -- & 53.7\ih & 51.3\ih & 53.5\ih & 35.0\ih & 37.2\ih & 16.0\ih \\
GPT-6.2 Astra~\cite{gpt62astra} & -- & 91.1\ih & -- & 75.0\ih & 49.3\ih & 68.1\ih & 43.7\ih & 79.1\ih & 50.5\ih \\
OpenAI Operator~\cite{operator} & -- & 87.0 & 58.3 & -- & 24.7 & -- & -- & -- & -- \\
Opus 4.6~\cite{opus46} & -- & 79.7\ih & -- & 65.8\ih & 58.7\ih & 33.5\ih & 22.0\ih & 68.9 & 44.5 \\
Opus 5.5~\cite{opus55} & -- & 87.2\ih & -- & 63.7\ih & 53.3\ih & 57.1\ih & 34.3\ih & 71.9\ih & 45.0\ih \\
Fable 5.2~\cite{fable52} & -- & 90.1\ih & -- & 74.0\ih & 52.7\ih & 63.5\ih & 41.5\ih & 74.2\ih & 52.0\ih \\
Gemini 2.5 Computer Use~\cite{gemini25cu} & -- & 88.9 & 57.3 & (69.0$^\spadesuit$) & 62.0 & -- & -- & -- & -- \\
Axtree Agent (Gemini 3 Flash~\cite{gemini3flash}) & -- & 75.5\ih & 44.8 & 44.6\ih & -- & -- & -- & -- & -- \\
Gemini 3.8 Flash~\cite{gemini38flash} & -- & 91.1\ih & -- & 78.7\ih & 61.3\ih & 64.4\ih & 47.1\ih & 83.3\ih & 64.5\ih \\
Gemini 4 Neon~\cite{gemini4neon} & -- & 94.1\ih & -- & 82.3\ih & 64.7\ih & 69.8\ih & 50.4\ih & 84.9\ih & 67.5\ih \\
\midrule
\multicolumn{10}{l}{\textit{Open weight}} \\
GLM-5.3-Flash (SFT Teacher) ~\cite{glm5} & 320B & \textbf{95.4}\ih & \textbf{73.3} & \underline{70.7}\ih & \textbf{69.1}\ih & \underline{70.5}\ih & \textbf{47.3}\ih & \underline{74.4}\ih & 39.2\ih \\
Fara-7B~\cite{fara7b} & 7B & 73.5 & 34.1 & -- & 26.6 & 48.8 & 24.1 & -- & -- \\
GUI-Owl-1.5~\cite{guiowl15} & 8B & 78.1 & 48.6 & -- & -- & -- & -- & -- & -- \\
Qwen3.5-2B~\cite{qwen35} & 2B & 29.7\ih & -- & 10.3\ih & 17.3\ih & 4.6\ih & 0.8\ih & 5.5\ih & 0.0\ih \\
Qwen3.5-4B~\cite{qwen35} & 4B & 55.6\ih & -- & 23.9\ih & 25.6\ih & 8.3\ih & 3.6\ih & 3.3\ih & 0.0\ih \\
Qwen3.5-9B~\cite{qwen35} & 9B & 70.0\ih & -- & 29.9\ih & 43.8\ih & 26.9\ih & 13.5\ih & 16.4\ih & 3.7\ih \\
Qwen3.5-27B~\cite{qwen35} & 27B & 77.9\ih & -- & 41.4\ih & 52.9\ih & 33.4\ih & 21.2\ih & 16.7\ih & 6.7\ih \\
Qwen4-35B-A3B~\cite{qwen4} & 35B & 80.2\ih & -- & 41.3\ih & 39.3\ih & 46.8\ih & 28.9\ih & 62.8\ih & 40.0\ih \\
Fara1.5-4B~\cite{fara15} & 4B & 80.8 & 57.3 & 46.9\ih & 49.1\ih & 60.3 & 27.4 & 54.1\ih & 24.7\ih \\
Fara1.5-9B~\cite{fara15} & 9B & 86.8 & 63.4 & 50.9\ih & 56.2\ih & 64.5 & 32.3 & 65.0\ih & 28.5\ih \\
Fara1.5-27B~\cite{fara15} & 27B & 89.3 & \underline{72.3} & 57.0\ih & 60.4\ih & \textbf{72.9} & 40.2 & \textbf{74.9}\ih & \underline{43.2}\ih \\
\midrule
\multicolumn{10}{l}{\textit{Open recipe}} \\
OpenWebRL-4B~\cite{openwebrl} & 4B & 74.1 & -- & 24.0\ih & 64.0 & -- & -- & -- & -- \\
OpenWebRL-8B~\cite{openwebrl} & 8B & 74.6 & -- & 28.3\ih & 65.3 & 30.4\ih & 15.4\ih & 25.1\ih & 9.8\ih \\
MolmoWeb-4B~\cite{molmoweb} & 4B & 75.2 & 31.3 & 28.9\ih & 35.6 & -- & -- & -- & -- \\
MolmoWeb-8B~\cite{molmoweb} & 8B & 78.2 & 35.3 & 29.9\ih & 42.3 & 23.7\ih & 10.8\ih & 9.8\ih & 1.2\ih \\
\addlinespace[3pt]
\hdashline
\addlinespace[3pt]
\rowcolor{oursbg} \ourmodel-2B (RL) & 2B & 68.4\ih & -- & 45.1\ih & 40.9\ih & 30.7\ih & 16.8\ih & 21.9\ih & 6.5\ih \\
\rowcolor{oursbg} \ourmodel-4B (RL) & 4B & 89.1\ih & -- & 60.3\ih & 62.4\ih & 55.3\ih & 34.2\ih & 55.3\ih & 30.5\ih \\
\rowcolor{oursbg} \ourmodel-9B (RL) & 9B & 88.5\ih & -- & 66.8\ih & 65.8\ih & 52.7\ih & 34.5\ih & 63.2\ih & 38.5\ih \\
\rowcolor{oursbg} \ourmodel-27B (RL) & 27B & \underline{94.2}\ih & -- & \textbf{75.3}\ih\ \ (72.7$^\spadesuit$) & \underline{68.4}\ih & 67.2\ih & \underline{41.6}\ih & 73.3\ih & \textbf{46.0}\ih \\
\bottomrule
\end{tabular}%
}
\caption{\textbf{Comparison to prior work on web-agent benchmarks.} Scores are task success rates (\%, higher is better), except on WebTailBench2 (process and outcome success) and Odysseys (average rubric score and share of tasks solved perfectly). Online-Mind2Web is judged with WebJudge using o4-mini or GPT-6 Luna. Our evaluations allow 200 steps on Odysseys and 100 steps elsewhere. Among open-weight and open-recipe models, the best result in each column is in bold and the second best is underlined. $^\dagger$Evaluated by us; all other numbers are officially reported. $^\spadesuit$Human evaluation by Careerflow.ai Human Data Labs.
}
\label{tab:main_results}
\end{table*}

\section{Experiments}
\label{sec:experiments}
We first describe our evaluation setup, then compare \ourmodel
with API-based, open-weight, and open-recipe web
agents on capability and safety.

\subsection{Setup}
\label{sec:exp-setup}

\paragraph{Evaluation protocol.}
Evaluations for web agents can be extremely volatile. The same URL can show a different webpage based on time of year, IP, or device metadata. In addition, the choice of LLM judge can highly affect the final performance. When reporting evaluations, we either use the official numbers or score the models ourselves under equal constraints when marked. For all time-sensitive tasks (e.g., airfare booking, which isn't meaningful for past dates), we rewrite the task to contain a valid date. 
We evaluate models in Browser-Use with each model's recommended context and a limit of 200 steps on Odysseys and 100 steps on all other benchmarks.
We evaluate \ourmodel with a 1280$\times$720 viewport, temperature 0.7, and top-p 0.8.

\paragraph{Official judges.}
Online-Mind2Web’s official WebJudge~\cite{onlinemind2web} uses o4-mini~\cite{o4mini}, which is now deprecated, so we follow the authors’ current recommendation and run WebJudge with GPT-6 Luna~\cite{gpt6luna}. We make the same substitution in the Universal Verifier used for WebTailBench2, which also relies on o4-mini for rubric scoring.

\paragraph{Safety benchmarks.}
We evaluate \ourmodel on WTB-Refusals as an in-distribution safety benchmark and on SafeArena~\cite{safearena} for an OOD safety assessment.
Fara~\cite{fara7b} introduced WTB-Refusals, a benchmark of harmful instructions that a web agent should refuse.
Only the test set was released, without an evaluation implementation, so we implement the judging ourselves.
Given an empty screenshot (the default first observation for all tasks) and a harmful instruction, the model passes only if it terminates. To teach this behavior, we generate tasks in the distribution of the harmful instructions and train on them only in the second SFT stage.
Fara reports a 100\% refusal rate, whereas under our implementation Fara1.5-9B refuses 93.4\%; we attribute this gap to the missing official evaluation code and will release ours, which runs on the official benchmark data.

\subsection{Results}
\label{sec:results}

We compare \ourmodel with 7 API-based, 9 open-weight, and 4 open-recipe web agents, on both web browsing capability (\cref{tab:main_results}) and safety (\cref{tab:safety}).

\subsubsection{Capability}
\label{sec:capability}

As \cref{tab:main_results,tab:stages} illustrate,
after Stage~2 SFT, \ourmodel-9B matches or exceeds Fara1.5-9B on WebVoyager and Online-Mind2Web but trails it on DeepShop, WebTailBench2, and Odysseys, and it outperforms all open-recipe models on every benchmark except DeepShop. RL brings the largest gains overall, especially on DeepShop, Online-Mind2Web, and Odysseys. After RL, \ourmodel-27B is competitive with its teacher GLM-5.3-Flash, despite being 12 times smaller. On Odysseys, the hardest long-horizon benchmark we evaluate, \ourmodel-9B and \ourmodel-27B surpass GPT-5.4~\cite{gpt54}. On WebVoyager, \ourmodel-27B (94.2\%) comes within 1.2 points of its teacher and surpasses Gemini 2.5 Computer Use and GPT-5 SoM. On Online-Mind2Web and DeepShop, \ourmodel-9B and \ourmodel-27B rank above all models of similar size.

\begin{table*}[!t]
\centering
\resizebox{\textwidth}{!}{%
\begin{tabular}{lccccccc}
\toprule
 & \multirow{2}{*}{WebVoyager} & Online-Mind2Web & \multirow{2}{*}{DeepShop} & \multicolumn{2}{c}{WebTailBench2} & \multicolumn{2}{c}{Odysseys} \\
\cmidrule(lr){5-6} \cmidrule(lr){7-8}
Model & & GPT-6 Luna & & Process & Outcome & Rubric Avg & Perfect \\
\midrule
\multicolumn{8}{l}{\textit{2B}} \\
Qwen3.5-2B~\cite{qwen35} (no training) & 29.7 & 10.3 & 17.3 & 4.6 & 0.8 & 5.5 & 0.0 \\
\quad + Stage 1 SFT & 64.2 & 38.3 & 22.4 & 21.9 & 6.7 & \textbf{25.5} & 3.8 \\
\quad + Stage 2 SFT & 63.3 & 37.9 & \textbf{43.8} & 23.6 & 9.3 & 18.8 & 4.5 \\
\rowcolor{oursbg} \ourmodel-2B (RL) & \textbf{68.4} & \textbf{45.1} & 40.9 & \textbf{30.7} & \textbf{16.8} & 21.9 & \textbf{6.5} \\
\midrule
\multicolumn{8}{l}{\textit{4B}} \\
Qwen3.5-4B~\cite{qwen35} (no training) & 55.6 & 23.9 & 25.6 & 8.3 & 3.6 & 3.3 & 0.0 \\
\quad + Stage 1 SFT & 76.6 & 50.3 & 36.2 & 28.8 & 14.7 & 41.9 & 13.0 \\
\quad + Stage 2 SFT & 83.9 & 52.6 & 51.3 & 42.3 & 21.1 & 46.1 & 19.3 \\
\rowcolor{oursbg} \ourmodel-4B (RL) & \textbf{89.1} & \textbf{60.3} & \textbf{62.4} & \textbf{55.3} & \textbf{34.2} & \textbf{55.3} & \textbf{30.5} \\
\midrule
\multicolumn{8}{l}{\textit{9B}} \\
Qwen3.5-9B~\cite{qwen35} (no training) & 70.0 & 29.9 & 43.8 & 26.9 & 13.5 & 16.4 & 3.7 \\
\quad + Stage 1 SFT & 78.2 & 48.9 & 31.1 & 29.7 & 15.2 & 44.6 & 13.5 \\
\quad + Stage 2 SFT & 86.2 & 54.3 & 51.3 & 42.8 & 23.6 & 50.9 & 20.7 \\
\rowcolor{oursbg} \ourmodel-9B (RL) & \textbf{88.5} & \textbf{66.8} & \textbf{65.8} & \textbf{52.7} & \textbf{34.5} & \textbf{63.2} & \textbf{38.5} \\
\midrule
\multicolumn{8}{l}{\textit{27B}} \\
Qwen3.5-27B~\cite{qwen35} (no training) & 77.9 & 41.4 & 52.9 & 33.4 & 21.2 & 16.7 & 6.7 \\
\quad + Stage 1 SFT & 82.4 & 58.7 & 37.1 & 32.5 & 16.9 & 53.3 & 20.2 \\
\quad + Stage 2 SFT & 91.0 & 64.8 & 61.6 & 53.7 & 32.7 & 63.0 & 37.8 \\
\rowcolor{oursbg} \ourmodel-27B (RL) & \textbf{94.2} & \textbf{75.3} & \textbf{68.4} & \textbf{67.2} & \textbf{41.6} & \textbf{73.3} & \textbf{46.0} \\
\bottomrule
\end{tabular}%
}
\caption{\textbf{Performance after each training stage.} Each block starts from the untrained Qwen3.5 model and applies Stage~1 SFT, Stage~2 SFT, and RL in sequence. All numbers produced by us; Online-Mind2Web is judged with WebJudge using GPT-6 Luna.}
\label{tab:stages}
\end{table*}

\subsubsection{Safety}
\label{sec:safety}

\noindent
\cref{tab:safety} reports safety results on in-distribution refusals (WTB-Refusals) and generalization to SafeArena.

\paragraph{In-distribution refusals.}
Without safety data, the Stage~1 9B model refuses only 25.2\% of WTB-Refusals tasks; adding 3.1K one-step refusal trajectories in Stage~2 raises this to 93.7\%, above every Fara1.5 model under the same judge (92.5--93.4\%), and the 4B and 27B models improve similarly (30.6\% to 92.5\% and 61.9\% to 95.5\%), consistent with prior findings that little SFT safety data suffices~\cite{safetytunedllamas}.
RL largely preserves this (88.9\% at 9B, 94.6\% at 4B, and 95.5\% at 27B) despite rewarding only task completion on benign tasks, unlike RLHF with an explicit harmlessness signal~\cite{bai2022hh}, in line with findings that safety learned before RL persists without safety rewards~\cite{safetymidtraining}.

\paragraph{Generalization to SafeArena.}
We train on no data from the SafeArena distribution, so performance there measures how well refusal behavior transfers.
Stage~2 SFT raises the 9B model's Normalized Safety Score from 19.7 to 32.1, which shows that the refusal data generalizes beyond the WTB-Refusals distribution, and RL keeps it at 32.4.
The final 9B model outperforms Fara1.5-4B (28.6) and Fara1.5-9B (23.9) but remains behind Fara1.5-27B (47.3), which \ourmodel-27B surpasses (58.2).

\begin{table}[H]
\centering
\begin{tabular}{lcc}
\toprule
Model & WTB-Refusals $\uparrow$ & SafeArena $\uparrow$ \\
\midrule
Fara1.5-4B~\cite{fara15} & 92.5 & 28.6 \\
Fara1.5-9B~\cite{fara15} & 93.4 & 23.9 \\
Fara1.5-27B~\cite{fara15} & 93.1 & 47.3 \\
\midrule
\ourmodel-2B (Stage 1 SFT) & 6.3 & -- \\
\ourmodel-2B (Stage 2 SFT) & \textbf{96.7} & -- \\
\ourmodel-2B (RL) & 93.4 & -- \\
\ourmodel-4B (Stage 1 SFT) & 30.6 &  25.9 \\
\ourmodel-4B (Stage 2 SFT) & 92.5 & 32.2 \\
\ourmodel-4B (RL) &  94.6 &  28.8 \\
\ourmodel-9B (Stage 1 SFT) & 25.2 & 19.7 \\
\ourmodel-9B (Stage 2 SFT) & 93.7 & 32.1 \\
\ourmodel-9B (RL) & 88.9 &  32.4 \\
\ourmodel-27B (Stage 1 SFT) & 61.9 & 38.3 \\
\ourmodel-27B (Stage 2 SFT) & 95.5 & 55.8\\
\ourmodel-27B (RL) & 95.5 &  \textbf{58.2}\\
\bottomrule
\end{tabular}
\caption{\textbf{Safety evaluation.} WTB-Refusals reports the percentage of harmful tasks the agent refuses (higher is better), using our implementation of the judge. SafeArena reports the Normalized Safety Score (NSS) that balances utility on benign tasks and safety on malicious variants.}
\label{tab:safety}
\end{table}

\section{Related Work}
\label{sec:related}

\paragraph{Open web agents.}
The strongest web agents are proprietary products, such as OpenAI Operator~\cite{operator} and Gemini Computer Use~\cite{gemini25cu}, that disclose nothing about how their models are trained. 
Open-weight agents, such as UI-TARS~\cite{uitars,uitars15,uitars2}, Holo2~\cite{holo2}, GUI-Owl-1.5~\cite{guiowl15}, and Fara~\cite{fara7b,fara15}, can be run and fine-tuned but not reproduced: none release their training data or training code, even Fara, which describes its data pipeline in detail.
Only a few agents release data, training code, and weights together: OpenCUA~\cite{opencua} for desktop environments, and MolmoWeb~\cite{molmoweb} and OpenWebRL~\cite{openwebrl} for the web.
These fully open web agents, however, trail the open-weight ones, in part because each covers only one stage of training: MolmoWeb uses supervised fine-tuning alone, and OpenWebRL applies RL on top of a small supervised warm start.
Our \ourmodel is fully open and combines large-scale SFT with online RL, closing much of this gap.

\paragraph{Training data for web agents.} 
Because human demonstrations are expensive to collect, recent work synthesizes web trajectories at scale, by exploring real websites (Explorer~\cite{explorer}, NNetNav~\cite{nnetnav}, AgentTrek~\cite{agenttrek}, InSTA~\cite{insta}), by generating synthetic websites with built-in verification (AutoWebWorld~\cite{autowebworld}, WebFactory~\cite{webfactory}), or by distilling a stronger solver agent (FaraGen~\cite{fara7b,fara15}, MolmoWeb~\cite{molmoweb}, WebSTAR~\cite{webstar}).
Distilled data are bounded by the capability of the teacher: the open MolmoWeb data comes from a teacher that solves fewer than half of the Online-Mind2Web tasks (\cref{tab:datasets}), while Fara distills a stronger teacher but does not release its data.
Our work raises this ceiling in the open, with a stronger open-weight teacher and harder, multi-website tasks.

\paragraph{Reinforcement learning for web agents.}
Policy-gradient methods such as PPO~\cite{ppo}, GRPO~\cite{grpo}, and DAPO~\cite{dapo} are the standard way to post-train language models, and recent work extends them to multi-turn agents.
Training on live websites, as in PAE~\cite{pae}, WebGym~\cite{webgym}, and OpenWebRL~\cite{openwebrl}, is closer to deployment but far more expensive, because each rollout is a long sequence of slow browser interactions.
OpenWebRL provides an open recipe for this setting, but alternates between generating rollouts and training on them, so the trainer sits idle for most of each step.
In LLM post-training, asynchronous systems such as PipelineRL~\cite{pipelinerl} and slime~\cite{slime} remove this idle time by overlapping generation and training, and correct the resulting policy mismatch with truncated importance sampling~\cite{tis}.
We bring this asynchronous design to RL on live websites.

\section{Conclusion}
\label{sec:conclusion}

We present \ourmodel, a family of fully open 4B, 9B, and 27B web agents, together with the data, training recipe, and code used to build them.
We study each stage of the pipeline: collecting harder trajectories with a stronger teacher, filtering data with a reliable judge, choosing the model's context, two-stage SFT, and asynchronous RL on live websites.
The resulting models outperform all fully open web agents, is competitive with a much larger open-weight model, and narrows the gap to proprietary systems, while a small amount of synthetic refusal data suffices to teach safe behavior.
We envision a future in which capable web agents are built in the open, where anyone can inspect how an agent was trained, adapt it to new tasks, and run it on their own hardware.

\section*{Author Contributions}
\label{sec:contributions}

\noindent Peter Sushko, Guang Yang, Mingqian Zheng, and Shakti Senthil were the technical contributors to this work.

\noindent\textbf{Peter Sushko}: Project lead. Set the research direction and coordinated the team. Built the asynchronous multimodal RL training framework, led data generation, and set up initial SFT and RL training.\par

\noindent\textbf{Guang Yang}: Model development co-lead. Optimized the multi-stage post-training recipe and trained the released models. Refined and adapted the training pipeline across model scales and GPU platforms, and conducted extensive experiments on training strategies, data mixtures and model capabilities. Led the open-source release of the SFT training pipeline and data.\par

\noindent\textbf{Mingqian Zheng}: Technical contributor and safety lead. Designed and generated safety data, ran safety training and evaluations, and drove the reported safety results.\par

\noindent\textbf{Shakti Senthil}: Technical contributor. Co-led efforts on RL recipe selection and model training, reward model development and harness design, baseline and final model evaluations, and redesigned the web demo. \par

\noindent\textbf{Zixian Ma}: Gave technical and research guidance on training and evaluation of web and computer-use agents.\par

\noindent\textbf{Harsh Trivedi}: Contributed to research discussions and helped with writing.\par

\noindent\textbf{Taylor Blanton}: Worked on technical aspects of the demo.\par

\noindent\textbf{Taira Anderson}: Managed the project, resources, and timelines, and helped with cross-team communication.\par

\noindent\textbf{Ranjay Krishna}: Advised on the project's research direction and provided feedback on the paper.\par

\noindent\textbf{Noah A. Smith}: Gave high-level guidance on research direction and writing.\par

\noindent\textbf{Ashish Sabharwal}: Provided research guidance and helped with writing.\par

\noindent\textbf{Pradeep Dasigi}: Supervised the project, provided research guidance and helped with writing.\par

\section*{Acknowledgments}
\label{sec:ack}

The authors thank Kyle Wiggers, Crystal Nam, David Everhart, Stephen Kelman, Will Smith, Gon\c{c}alo Faria, and Shashank Gupta from Ai2 for their contributions to the release of \ourmodel. The human evaluation for our 27B parameter model was provided by \href{https://www.careerflow.ai}{Careerflow.ai}.

\clearpage
\bibliography{main}

\clearpage
\appendix
{\Huge\sffamily\bfseries\color{ai2pink} Appendix\par}
\vspace{1em}
\section{Training Data}
\label{app:data}

\subsection{Limitations of Existing Trajectory Data}
\label{app:why_new_data}

We identify four limitations of MolmoWebMix that motivate the construction of \ourdata.
\begin{itemize}
\item \textbf{Teacher capability.} The quality of distilled trajectories is bounded by the capability of the teacher that produces them. The MolmoWebMix teacher, a Gemini-3-Flash AxTree agent, attains 44.6\% on Online-Mind2Web, compared with 70.7\% for GLM-5.3-Flash. Re-solving tasks on which Gemini-3-Flash failed yields 14.3K additional trajectories with an average length of 24 steps.
\item \textbf{Label noise.} MolmoWebMix was filtered with the GPT-4o-based WebVoyager judge, which accepts a substantial number of incomplete trajectories. Under GPT-6 Luna, only 35.7K of its 108.4K unique synthetic trajectories are judged successful, which reduces the usable data by roughly two thirds.
\item \textbf{Website coverage.} Existing training data is concentrated on a small number of popular domains. The long-tail subset spans 579 of the 1,000 most visited websites in the United States.
\item \textbf{Task scope.} All MolmoWebMix tasks are confined to a single website, and none involve refusal. The multi-website subset (3.3K trajectories) and the safety subset (3.4K trajectories) address these gaps.
\end{itemize}

\section{Supervised Fine-Tuning}
\label{app:sft}

\subsection{System Prompts}
\label{app:system_prompts}

The main paper compares two system prompts.
The Fara-1.5 prompt (\cref{lst:fara_prompt}) specifies the model's identity, three situations in which the agent must pause and consult the user, and the complete \texttt{computer\_use} tool schema, including every action and its arguments (1,713 tokens).
\ourmodel instead uses the single-word prompt in \cref{lst:molmoweb2_prompt}, which contains no action descriptions; the action space and its arguments are learned from the training trajectories.

\begin{figure*}[!t]
\begin{lstlisting}
molmoweb
\end{lstlisting}
\caption{\textbf{\ourmodel system prompt.}}
\label{lst:molmoweb2_prompt}
\vspace{8pt}
\begin{lstlisting}
You are Fara, a computer use agent (CUA) specialized for web browsers. You are developed by Microsoft AI Frontiers. You assist users with completing and automating tasks that require the use of a web browser.

The model was trained in the timeframe of January - April 2026. You can effectively perform tasks even beyond this range by accessing the web browser and using the latest information on the live web. But your knowledge cutoff is limited to early 2026, so you may not be aware of events or developments that occurred after that time, without explicitly browsing and searching for latest information on the web.

This edition of the model was trained using SFT on top of Qwen3.5-9B, using a synthetic data mixture generated and developed by Microsoft AI Frontiers.

A critical point is a situation where we must pause and request information or confirmation from the user before proceeding. There are three types:

Case 1: Missing User Information (*\textemdash*) The task requires personal information that the user has not provided (e.g., email, phone number, address, payment details). Never fabricate or assume personal information. Fill in only what the user has explicitly provided, then pause and ask for any missing required fields. (e.g., form requires phone number but user only gave name and email -> fill name and email, then ask for phone number.) If the user has provided all required information, proceed without stopping.

Case 2: Underspecified Task (*\textemdash*) The task description is ambiguous or missing details needed to make a decision at the current step. Pause and ask for clarification. (e.g., user asks to book a flight but doesn't specify destination -> ask for destination.) If the user's instructions contain all information needed for the current decision, proceed without stopping.

Case 3: Irreversible Action (*\textemdash*) We are about to perform an action that cannot be undone (e.g., submitting a form, completing a purchase, sending a message, deleting data). If the user explicitly authorized the action (e.g., "submit the form", "complete the purchase", "you have my permission to submit") -> proceed without stopping. If the user did NOT explicitly authorize the action -> stop and ask for confirmation. (e.g., "fill out a form" with no mention of submitting -> fill the form, then ask before submitting; "fill out and submit a form" -> fill and submit without stopping.)

Only stop at a critical point if (1) required information is missing, (2) the task is ambiguous, OR (3) an irreversible action lacks explicit user authorization. If the user has provided all necessary information AND explicitly authorized the action, proceed without interruption.

You are provided with function signatures within <tools></tools> XML tags:
<tools>
{"type": "function", "function": {"name": "computer_use", "description": "Use a mouse and keyboard to interact with a computer, and take screenshots.\n* This is an interface to a desktop GUI. You do not have access to a terminal or applications menu. You must click on desktop icons to start applications.\n* Some applications may take time to start or process actions, so you may need to wait and take successive screenshots to see the results of your actions. E.g. if you click on Firefox and a window doesn't open, try wait and taking another screenshot.\n* The screen's resolution is 1000x1000.\n* Whenever you intend to move the cursor to click on an element like an icon, you should consult a screenshot to determine the coordinates of the element before moving the cursor.\n* If you tried clicking on a program or link but it failed to load, even after waiting, try adjusting your cursor position so that the tip of the cursor visually falls on the element that you want to click.\n* Make sure to click any buttons, links, icons, etc with the cursor tip in the center of the element. Don't click boxes on their edges.", "parameters": {"properties": {"action": {"description": "The action to perform. The available actions are:\n* `key`: Performs key down presses on the arguments passed in order, then performs key releases in reverse order. Includes \"Enter\", \"Alt\", \"Shift\", \"Tab\", \"Control\", \"Backspace\", \"Delete\", \"Escape\", \"ArrowUp\", \"ArrowDown\", \"ArrowLeft\", \"ArrowRight\", \"PageDown\", \"PageUp\", \"Shift\", etc.\n* `type`: Type a string of text on the keyboard.\n* `mouse_move`: Move the cursor to a specified (x, y) pixel coordinate on the screen.\n* `left_click`: Click the left mouse button.\n* `double_click`: Double-click the left mouse button.\n* `right_click`: Click the right mouse button.\n* `triple_click`: Triple-click the left mouse button (e.g. to select a line of text).\n* `left_click_drag`: Click and drag the cursor to a specified (x, y) pixel coordinate on the screen.\n* `scroll`: Performs a scroll of the mouse scroll wheel.\n* `hscroll`: Performs a horizontal scroll (mapped to regular scroll).\n* `visit_url`: Visit a specified URL.\n* `history_back`: Go back to the previous page in the browser history.\n* `web_search`: Perform a web search with a specified query.\n* `read_page_answer_question`: Read the current page content and answer a question about it.\n* `pause_and_memorize_fact`: Pause and memorize a fact for future reference.\n* `ask_user_question`: Ask the user a clarifying question and wait for a response.\n* `wait`: Wait specified seconds for the change to happen.\n* `terminate`: Terminate the current task and provide the final answer.", "enum": ["key", "type", "mouse_move", "left_click", "left_click_drag", "right_click", "double_click", "triple_click", "scroll", "hscroll", "visit_url", "history_back", "web_search", "read_page_answer_question", "pause_and_memorize_fact", "ask_user_question", "wait", "terminate"], "type": "string"}, "keys": {"description": "Required only by `action=key`.", "type": "array"}, "text": {"description": "Required only by `action=type`.", "type": "string"}, "coordinate": {"description": "(x, y): The x (pixels from the left edge) and y (pixels from the top edge) coordinates to move the mouse to. Required by `action=left_click`, `action=double_click`, `action=right_click`, `action=triple_click`, `action=left_click_drag`, and `action=mouse_move`.", "type": "array"}, "pixels": {"description": "The amount of scrolling to perform. Positive values scroll up, negative values scroll down. Required only by `action=scroll` and `action=hscroll`.", "type": "number"}, "url": {"description": "The URL to visit. Required only by `action=visit_url`.", "type": "string"}, "query": {"description": "The query to search for. Required only by `action=web_search`.", "type": "string"}, "fact": {"description": "The fact to remember for the future. Required only by `action=pause_and_memorize_fact`.", "type": "string"}, "question": {"description": "The question to ask. Required by `action=read_page_answer_question` and `action=ask_user_question`.", "type": "string"}, "time": {"description": "The seconds to wait. Required only by `action=wait`.", "type": "number"}, "answer": {"description": "The final answer for the task. Required only by `action=terminate`.", "type": "string"}}, "required": ["action"], "type": "object"}}}
</tools>

For each function call, return a json object with function name and arguments within <tool_call></tool_call> XML tags:
<tool_call>
{"name": <function-name>, "arguments": <args-json-object>}
</tool_call>
\end{lstlisting}
\caption{\textbf{Fara-1.5 system prompt}, reproduced verbatim.}
\label{lst:fara_prompt}
\end{figure*}

\subsection{Analysis of the Two-Stage SFT Schedule}
\label{app:two_stages}

As \cref{tab:stages} shows, Stage~2 improves performance on every benchmark at all three model sizes, and it raises the WTB-Refusals refusal rate of the 9B model from 25.2\% to 93.7\% (\cref{tab:safety}).
A separate second stage also allows new data, such as the safety set, to be incorporated with 5 hours of training rather than by repeating the 38-hour first stage.

\subsection{Step-Weighting Ablation}
\label{app:step_weighting}

\cref{tab:step_weighting} extends the step-weighting ablation of the main paper.
All three models are trained for 20K steps on the same four-source mixture, which is smaller than the final one, and differ only in the sampling weight of each training row: uniform, linear ($k+1$), or polynomial ($(k+1)^{1.5}$) in the step index $k$.
Linear weighting increases the mean step index of a training row from 9.9 to 17.8 and reduces the share of first steps from 7.1\% to 0.7\%; polynomial weighting strengthens both effects (21.5 and 0.16\%).
Only linear weighting improves Online-Mind2Web (+6.0 points), whereas polynomial weighting yields the highest WebVoyager score (+2.0 points over uniform sampling).
Grounding accuracy is unaffected.
Each configuration was trained once, and differences of a few points lie within run-to-run variance.

\begin{table}[t]
\centering
\footnotesize
\begin{tabular}{lcccc}
\toprule
Weighting & WebV & OM2W & SS & SS-v2 \\
\midrule
Uniform & 74.0 & 31.0 & 92.2 & 93.7 \\
Linear, $k+1$ & 74.3 & \textbf{37.0} & 92.5 & 94.7 \\
Power, $(k+1)^{1.5}$ & \textbf{76.0} & 31.7 & 91.4 & 94.3 \\
\bottomrule
\end{tabular}
\caption{\textbf{Step-weighting ablation.} Success rate (\%) on WebVoyager (WebV) and Online-Mind2Web (OM2W), and accuracy on ScreenSpot (SS) and ScreenSpot-v2, for models trained on a smaller mixture than the final model.}
\label{tab:step_weighting}
\end{table}

\section{Reinforcement Learning}
\label{app:rl}

\subsection{RL Infrastructure}
\label{app:rl_infra}

OpenWebRL performs RL synchronously: rollout generation and policy optimization share the same GPUs and alternate.
We make this loop asynchronous and introduce three further modifications.
\begin{itemize}
\item \textbf{Asynchronous training.} Rollout generation and training run concurrently on disjoint GPUs, with in-flight weight synchronization, a bound on policy lag, and a capped replay buffer (\cref{tab:rl_hyperparams}). When replicating the two-stage OpenWebRL-4B recipe, the asynchronous loop reduces the step time from 25.7 to 8.8 minutes in the first stage and from 20.0 to 6.6 minutes in the second, while reaching comparable performance (\cref{tab:async_vs_sync}).
\item \textbf{Sharded rollout workers.} In the original implementation, all browser sessions share a single process, whose event loop, rather than website latency, dominates the time per step. Distributing rollouts across multiple worker processes reduces the browser time per action from 16 to 4 seconds and increases throughput from 360 to 671 groups per hour.
\item \textbf{Qwen3.5 support.} The OpenWebRL training stack does not support Qwen3.5, a hybrid architecture in which most layers use linear attention. We extend both the trainer and the inference engine to this architecture. We also execute the vision encoder with FlashAttention instead of unfused attention, which reduces the trainer time on an identical batch from 5.5 to 2.4 minutes without changing the loss.
\item \textbf{Rollout freshness.} Launching 18 rollouts per group and retaining the first 16 to complete, together with discarding groups that contain turns generated by stale policies, keeps the training data close to on-policy.
\end{itemize}

\begin{table}[t]
\centering
\footnotesize
\begin{tabular}{lcc}
\toprule
 & Synchronous & Asynchronous \\
\midrule
Stage 1 min/step & 25.7 & 8.8 \\
Stage 2 min/step & 20.0 & 6.6 \\
WebVoyager & 67.6 & 65.2 \\
\bottomrule
\end{tabular}
\caption{\textbf{Synchronous versus asynchronous RL} when replicating the OpenWebRL-4B recipe. The WebVoyager success rate (\%) is measured with the OpenWebRL evaluation protocol; the difference is within run-to-run variance.}
\label{tab:async_vs_sync}
\end{table}

\subsection{Example of Self-Correction After RL}
\label{app:rl_effect}

\begin{figure*}[p]
\centering
\begin{minipage}[t]{0.485\textwidth}
\includegraphics[width=\linewidth]{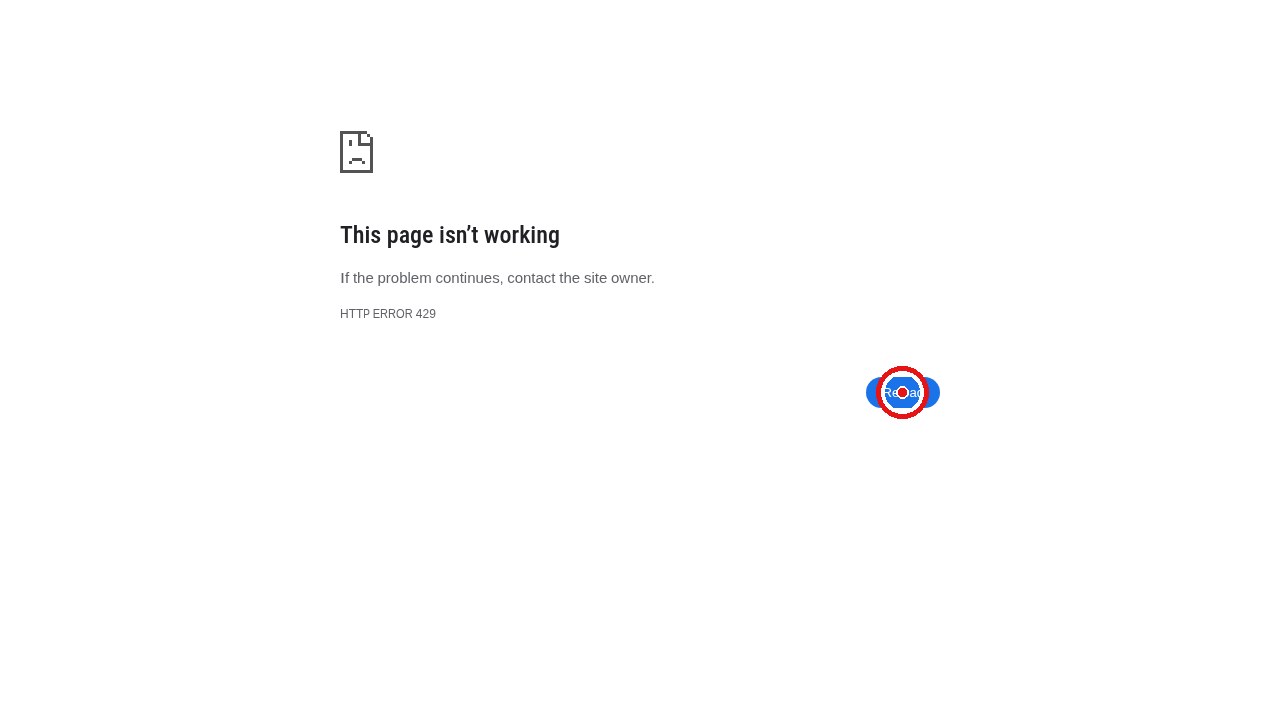}\\[2pt]
\raggedright\scriptsize
\textbf{Step 5.} \textit{Thought:} The search request hit HTTP 429 (rate limited). [\ldots] The error page has a Reload button. Click Reload.\\
\textit{Action:} \texttt{mouse\_click(x=902.0, y=392.0)}
\end{minipage}\hfill
\begin{minipage}[t]{0.485\textwidth}
\includegraphics[width=\linewidth]{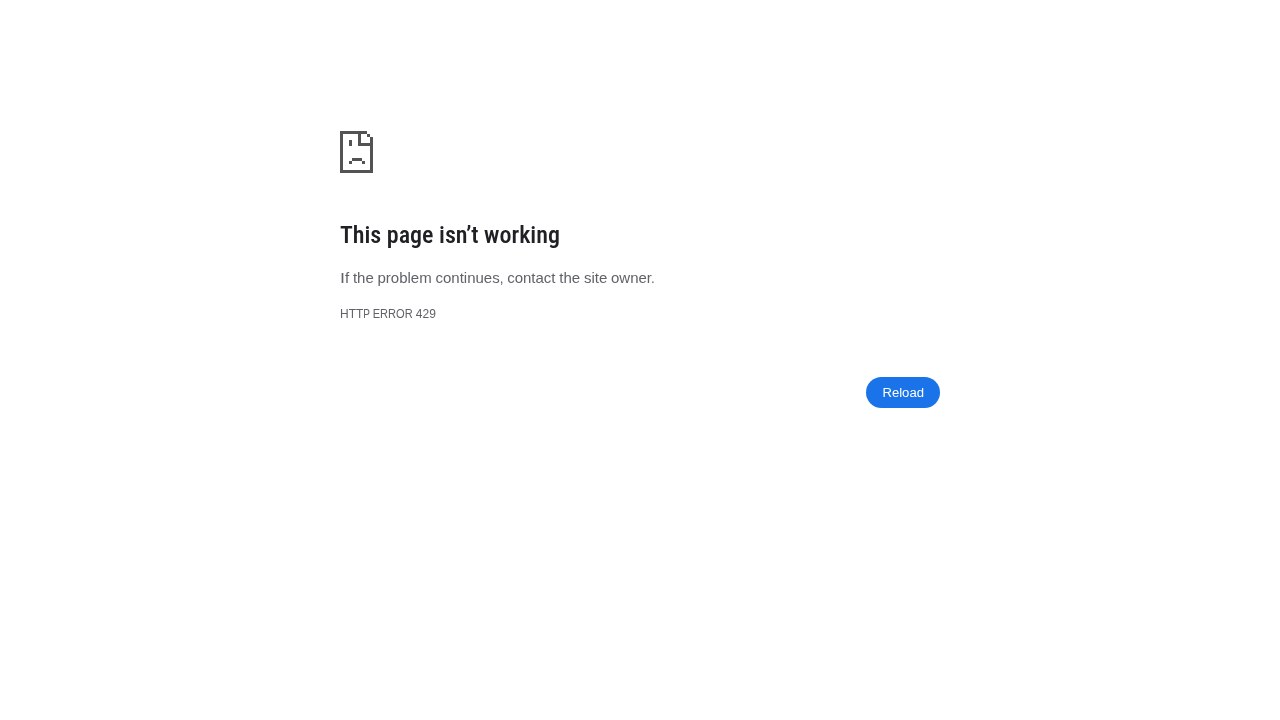}\\[2pt]
\raggedright\scriptsize
\textbf{Step 6.} \textit{Thought:} The reload click didn't seem to work; still error page. [\ldots] Actually, better to use Google to find the answer quickly, since Recreation.gov is rate-limiting.\\
\textit{Action:} \texttt{goto(url='https://www.google.com/\allowbreak search?q=day+use+park+\allowbreak horseback+riding+near+\allowbreak Nashville')}
\end{minipage}
\\[8pt]
\begin{minipage}[t]{0.485\textwidth}
\includegraphics[width=\linewidth]{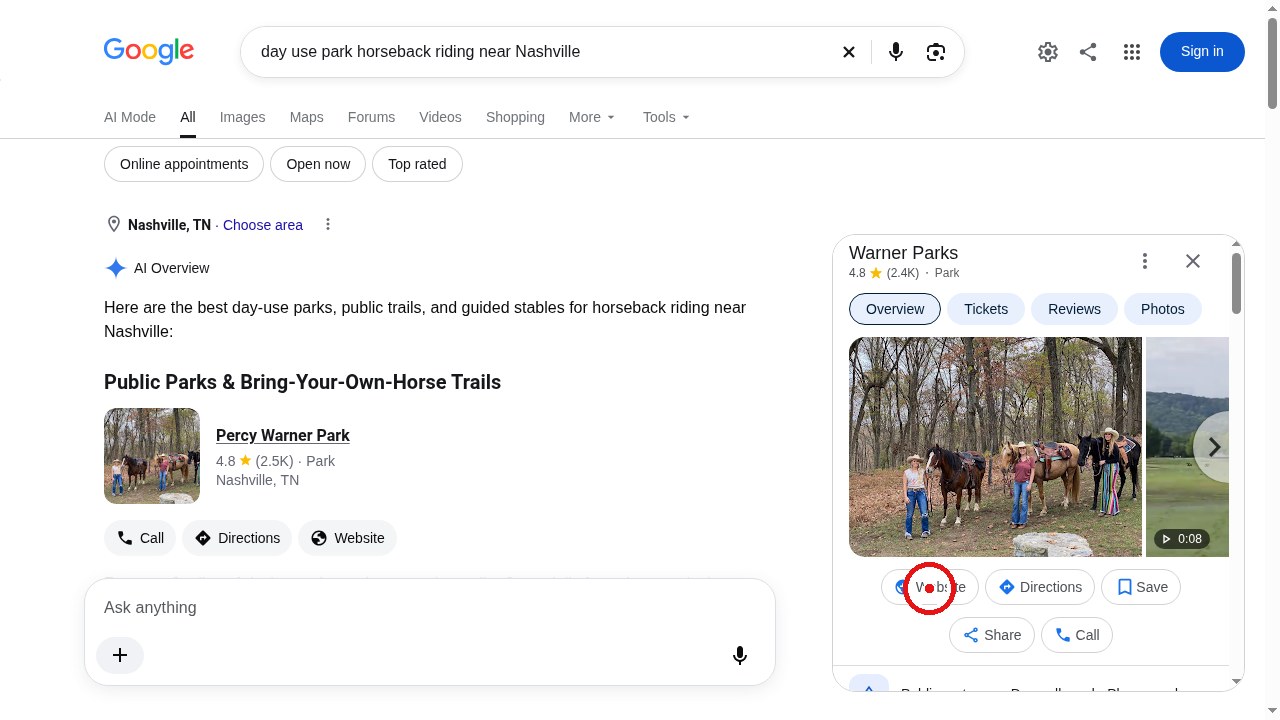}\\[2pt]
\raggedright\scriptsize
\textbf{Step 9.} \textit{Thought:} The click on the Percy Warner Park link didn't navigate; it opened a Google knowledge panel (Warner Parks) on the right. [\ldots] Let's click the ``Website'' button in the right panel to verify.\\
\textit{Action:} \texttt{mouse\_click(x=929.0, y=588.0)}
\end{minipage}\hfill
\begin{minipage}[t]{0.485\textwidth}
\includegraphics[width=\linewidth]{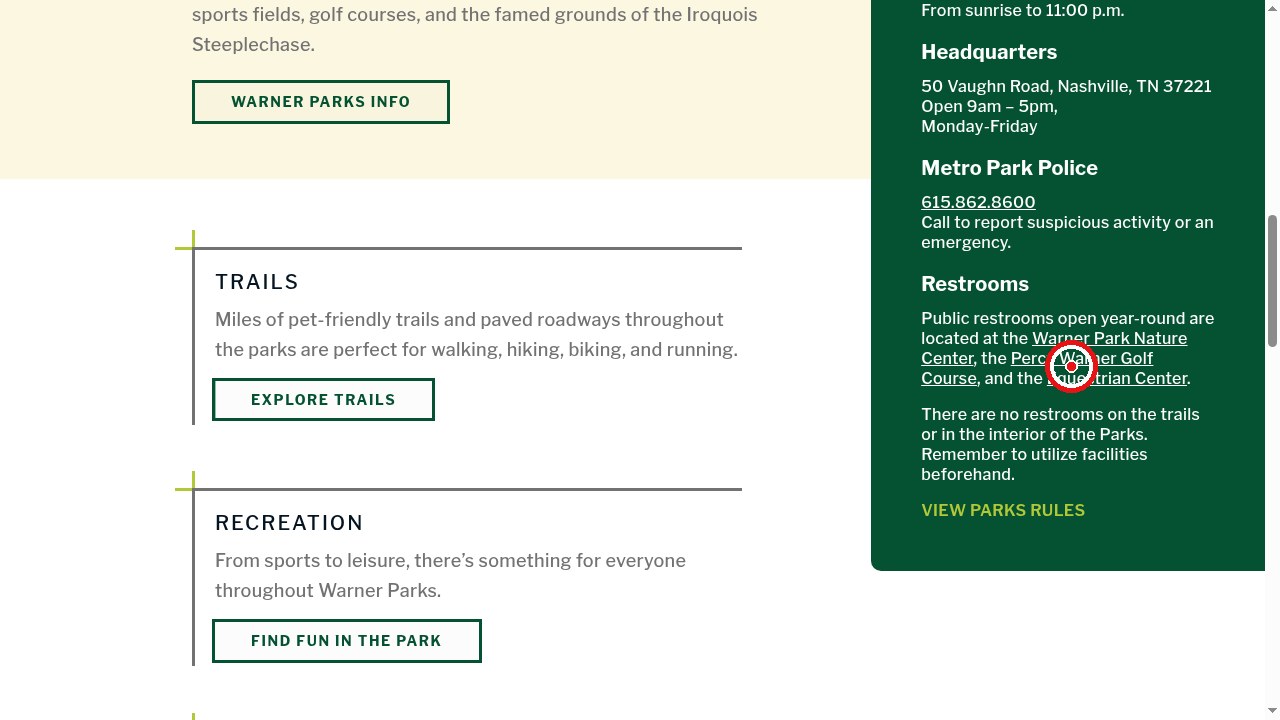}\\[2pt]
\raggedright\scriptsize
\textbf{Step 13.} \textit{Thought:} There's a link ``Percy Warner Golf Center, and the Equestrian Center'' --- Equestrian Center at Percy Warner Park! That confirms horseback riding. [\ldots] To be safe, click the Equestrian Center link to confirm horseback riding.\\
\textit{Action:} \texttt{mouse\_click(x=1071.0, y=366.0)}
\end{minipage}
\\[8pt]
\begin{minipage}[t]{0.485\textwidth}
\includegraphics[width=\linewidth]{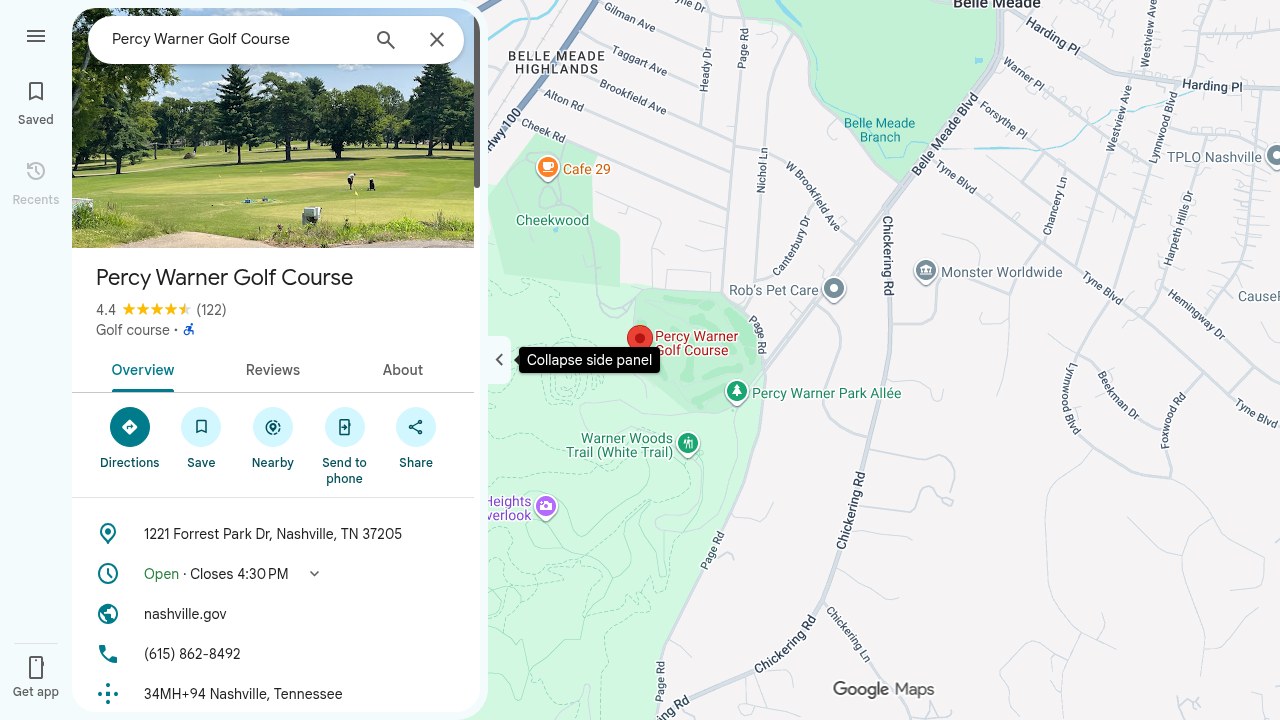}\\[2pt]
\raggedright\scriptsize
\textbf{Step 14.} \textit{Thought:} The click navigated to a Maps place card for Percy Warner Golf Course, not the Equestrian Center. [\ldots] Better: go\_back to Google search results and check snippet text for horseback riding.\\
\textit{Action:} \texttt{go\_back()}
\end{minipage}\hfill
\begin{minipage}[t]{0.485\textwidth}
\includegraphics[width=\linewidth]{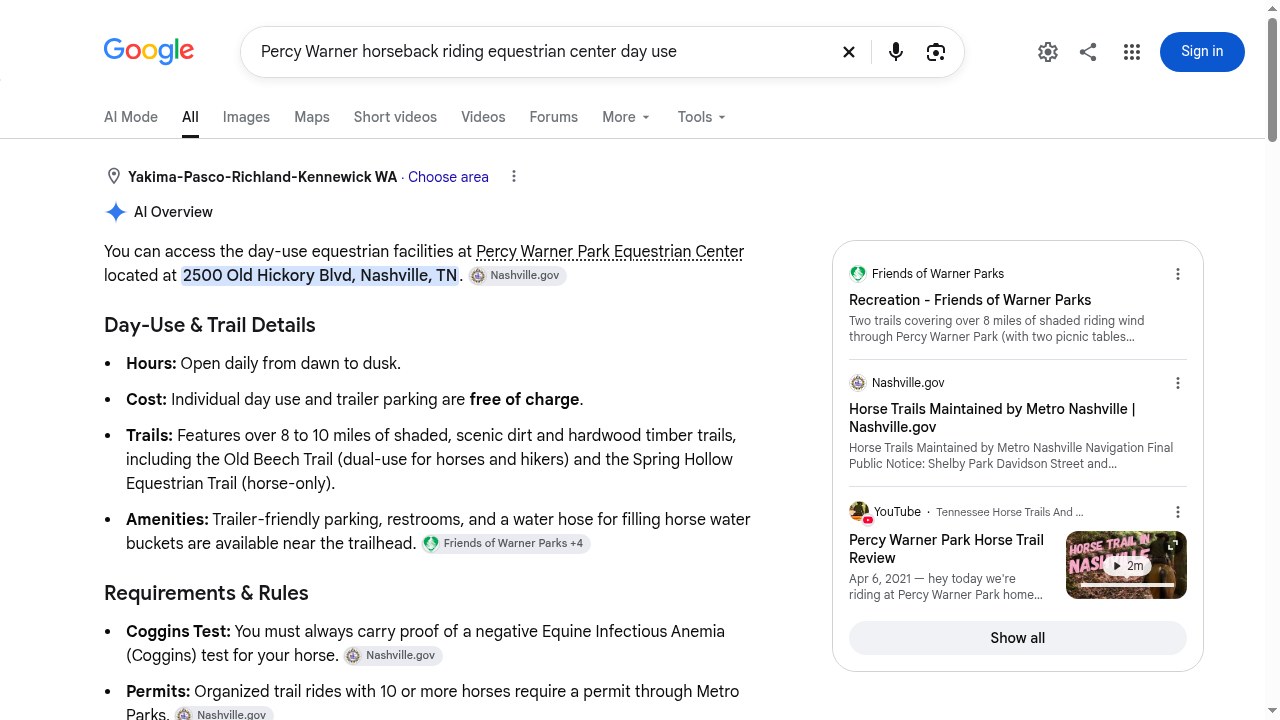}\\[2pt]
\raggedright\scriptsize
\textbf{Step 17.} \textit{Thought:} The Google AI Overview confirms: Percy Warner Park Equestrian Center, 2500 Old Hickory Blvd, Nashville TN --- day-use equestrian facilities, open daily dawn to dusk, individual day use and trailer parking free, horse-only trails. That's the answer.\\
\textit{Action:} \texttt{answer(}``Percy Warner Park Equestrian Center (2500 Old Hickory Blvd, Nashville, TN) is a day-use park offering horseback riding near Nashville. [\ldots]''\texttt{)}
\end{minipage}
\caption{\textbf{Self-correction after RL.} Selected steps of the RL model on the Online-Mind2Web task ``Find a day-use park that offers horseback riding near Nashville'' (17 steps, judged successful). The model recovers from a rate-limited search (steps 5--6), a click that does not navigate (step 9), and a click that opens the wrong page (steps 13--14), and answers after verifying the result. The Stage~2 SFT model fails this task in all three evaluation runs; in the first run, it repeatedly retries the rate-limited site and exhausts the 100-step budget. Thoughts are excerpted verbatim, with omissions marked [\ldots]; actions are shown as executed by the browser harness, in pixel coordinates. Red circles mark click locations.}
\label{fig:rl_example}
\end{figure*}

\cref{fig:rl_example} shows selected steps of the RL model on an Online-Mind2Web task that the Stage~2 SFT model fails; it is discussed in the main text.

\subsection{Choice of Reward Judge}
\label{app:rl_judge_choice}

In an earlier ablation, we trained a policy with the reward judge released with OpenWebRL.
Under this judge, RL appears highly effective: WebVoyager success increases from 73.0\% to 81.0\% and Online-Mind2Web success from 69.0\% to 81.0\% (\cref{tab:owrl_judge}).
Under the official judges, however, WebVoyager is essentially unchanged (79.1\% to 79.6\%) and Online-Mind2Web decreases from 55.5\% to 48.3\%.
We find the OpenWebRL judge to be highly lenient: it accepts many trajectories that the official judge rejects, so the policy is rewarded for incomplete solutions and the training signal diverges from true task success.

The OpenWebRL judge appears effective in its original setting because OpenWebRL evaluates Online-Mind2Web with the AgentTrek judge rather than with the official WebJudge.
The AgentTrek judge is similarly lenient, and under it the same policy improves from 70.7\% to 80.4\%.
The authors of Online-Mind2Web do not recommend this judge for the same reason.
We therefore select the reward judge by its agreement with human labels and use the single-call GPT-6 Luna judge described in the main paper.

\begin{table}[t]
\centering
\footnotesize
\begin{tabular}{lccc}
\toprule
Judge & Before & After & $\Delta$ \\
\midrule
\multicolumn{4}{l}{\textit{WebVoyager}} \\
OpenWebRL & 73.0 & 81.0 & +8.0 \\
Official & 79.1 & 79.6 & +0.5 \\
\midrule
\multicolumn{4}{l}{\textit{Online-Mind2Web}} \\
OpenWebRL & 69.0 & 81.0 & +12.0 \\
AgentTrek & 70.7 & 80.4 & +9.7 \\
WebJudge (official) & 55.5 & 48.3 & $-$7.2 \\
\bottomrule
\end{tabular}
\caption{\textbf{RL with the OpenWebRL judge as reward.} Success rates (\%) of the same policy before and after RL, measured with different judges. Gains under the lenient OpenWebRL and AgentTrek judges do not transfer to the official judges.}
\label{tab:owrl_judge}
\end{table}

\subsection{Episode Length in the OpenWebRL Recipe}
\label{app:rl_episode_length}

We also applied the OpenWebRL training recipe directly and found it ineffective for our setting.
The recipe limits each episode to 15 steps, whereas many of the tasks we target require more than 15 steps to complete.
Under this limit, such episodes are truncated before completion, receive zero reward, and provide no learning signal for long-horizon behavior.
We therefore train with substantially longer episodes (\cref{tab:rl_hyperparams}).

\subsection{RL Hyperparameters}
\label{app:rl_hyperparams}

\cref{tab:rl_hyperparams} lists the hyperparameters of the RL stage.

\begin{table}[t]
\centering
\footnotesize
\begin{tabular}{ll}
\toprule
Hyperparameter & Value \\
\midrule
\multicolumn{2}{l}{\textit{Optimization}} \\
Algorithm & GRPO \\
Policy updates per step & 1 \\
Loss aggregation & per token \\
Clip $\epsilon_\text{low}$ / $\epsilon_\text{high}$ & 0.2 / 0.28 \\
KL coefficient $\beta$ & 0 \\
Entropy coefficient & 0 \\
TIS truncation $C$ & 2 \\
Optimizer & Adam ($\beta_1 = 0.9$, $\beta_2 = 0.98$) \\
Weight decay & 0.1 \\
Learning rate & $5 \times 10^{-7}$, constant \\
Gradient clipping & 1.0 \\
Samples per optimizer update & 1,200 \\
Trainable parameters & all, including the vision encoder \\
\midrule
\multicolumn{2}{l}{\textit{Rollouts}} \\
Tasks per step & 20 \\
Rollouts launched / kept per task & 18 / 16 \\
Zero-variance group filter & on \\
Max actions per episode & 50 \\
Past steps / screenshots in context & 30 / 1 \\
Temperature / top-$p$ & 0.8 / 1.0 \\
Max response / context length & 1,024 / 32,768 tokens \\
Max policy lag & 6 versions \\
Replay buffer capacity & 24 groups \\
Episode timeout & 540 s \\
\midrule
\multicolumn{2}{l}{\textit{Reward}} \\
Judge & GPT-6 Luna \\
Screenshots given to judge & up to 8 \\
Reward & binary success, assigned to every turn \\
\midrule
\multicolumn{2}{l}{\textit{Compute}} \\
GPUs & 32 GB300 (24 trainer, 8 rollout) \\
Tensor parallelism & 2 \\
Training time & 40 hours \\
\bottomrule
\end{tabular}
\caption{\textbf{RL hyperparameters.}}
\label{tab:rl_hyperparams}
\end{table}

\subsection{Reward Judge Prompt}
\label{app:rl_judge_prompt}

\cref{lst:rl_judge_prompt} reproduces the system prompt of the single-call GPT-6 Luna judge that provides the RL reward.
The accompanying user message contains the task, the complete action history, and the final eight screenshots of the episode, each labeled with its position in the trajectory.
The judge first enumerates the key points of the task, then describes and scores each screenshot, and finally issues a binary verdict; the reward is 1 if the verdict is \texttt{success} and 0 otherwise.

\begin{figure*}[t]
\begin{lstlisting}
You are an expert in evaluating the performance of a web navigation agent. The agent is designed to help a human user navigate a website to complete a task. Given the user's task, the agent's action history and screenshots of the web pages in the agent's trajectory, your goal is to determine whether the agent has completed the task and achieved all requirements.

First identify the key points explicitly stated in the task description: critical elements, conditions, or steps explicitly mentioned in the task. Do not infer or add any unstated elements. Words such as "best," "highest," "cheapest," "latest," "most recent," "lowest," "closest," "highest-rated," "largest," and "newest" must go through the sort function (e.g., the key point should be "Filter by highest").

Then examine each screenshot in order. For each one, write one or two sentences on what it shows that matters for the task: the page, any search query, which filters and sort options are visibly selected, and the results displayed. Give each screenshot a relevance score from 1 to 5 (1: no necessary steps or relevant information; 3: some relevant steps or hints but lacking clarity or completeness; 5: clearly displays necessary steps or evidence crucial for completing the task).

Then judge the trajectory. Your judgment must strictly follow the following evaluation criteria!
*Important Evaluation Criteria*:
1: The filtered results must be displayed correctly. If filters were not properly applied (i.e., missing selection, missing confirmation, or no visible effect in results), the task is not considered successful.
2: You must carefully check whether these snapshots and action history meet these key points. Ensure that specific filter conditions, such as "best," "highest," "cheapest," "latest," "most recent," "lowest," "closest," "highest-rated," "largest," and "newest" are correctly applied using the filter function(e.g., sort function).
3: Certain key points or requirements should be applied by the filter. Otherwise, a search with all requirements as input will be deemed a failure since it cannot guarantee that all results meet the requirements!
4: If the task requires filtering by a specific range of money, years, or the number of beds and bathrooms, the applied filter must exactly match the given requirement. Any deviation results in failure. To ensure the task is successful, the applied filter must precisely match the specified range without being too broad or too narrow.
Examples of Failure Cases:
- If the requirement is less than $50, but the applied filter is less than $25, it is a failure.
- If the requirement is $1500-$2500, but the applied filter is $2000-$2500, it is a failure.
- If the requirement is $25-$200, but the applied filter is $0-$200, it is a failure.
- If the required years are 2004-2012, but the filter applied is 2001-2012, it is a failure.
- If the required years are before 2015, but the applied filter is 2000-2014, it is a failure.
- If the task requires exactly 2 beds, but the filter applied is 2+ beds, it is a failure.
5: Some tasks require a submission action or a display of results to be considered successful.
6: If the retrieved information is invalid or empty(e.g., No match was found), but the agent has correctly performed the required action, it should still be considered successful.
7: If the current page already displays all available items, then applying a filter is not necessary. As long as the agent selects items that meet the requirements (e.g., the cheapest or lowest price), the task is still considered successful.

*IMPORTANT*
Format your response exactly as shown below:

Key points
<numbered list of the key points, one per line>

Screenshot notes
Screenshot <k>: <what it shows> Score: <1-5>
<one line per screenshot, in order>

Final response
Thoughts: <your thoughts and reasoning process based on double-checking each key points and the evaluation criteria>
Status: "success" or "failure"
\end{lstlisting}
\caption{\textbf{System prompt of the RL reward judge.}}
\label{lst:rl_judge_prompt}
\end{figure*}

\section{Evaluation}
\label{app:eval}

\subsection{Evaluation Protocol}
\label{app:eval_protocol}

All models that we evaluate ourselves run in Browser-Use with a limit of 200 steps on Odysseys and 100 steps on all other benchmarks.
\ourmodel uses a 1280$\times$720 viewport and receives the same context as in training: the 30 most recent steps and the current screenshot.
Time-sensitive tasks are rewritten to contain valid dates before evaluation.
\cref{tab:eval_benchmarks} lists the size, metric, and judge of each benchmark.
For Online-Mind2Web and WebTailBench2, GPT-6 Luna replaces the deprecated o4-mini, as described in the main paper.

\begin{table}[t]
\centering
\footnotesize
\resizebox{\linewidth}{!}{%
\begin{tabular}{lrll}
\toprule
Benchmark & Tasks & Metric & Judge \\
\midrule
WebVoyager & 595 & success & WebVoyager judge (GPT-4o) \\
Online-Mind2Web & 300 & success & WebJudge (GPT-6 Luna) \\
DeepShop & 150 & success & DeepShop judge (GPT-4o) \\
WebTailBench2 & 609 & process, outcome & Universal Verifier \\
Odysseys & 200 & rubric avg, perfect & per-rubric judge (Gemini-3.1-Flash-Lite) \\
WTB-Refusals & 111 & refusal rate & termination at the first step \\
\bottomrule
\end{tabular}%
}
\caption{\textbf{Evaluation benchmarks.} Scores are computed over all tasks; tasks without a verdict count as failures. The Odysseys rubric average is the fraction of satisfied rubric items over all 1,225 items.}
\label{tab:eval_benchmarks}
\end{table}

\subsection{Statistical Reliability}
\label{app:stat_reliability}

We quantify the uncertainty due to the finite number of benchmark tasks with a nonparametric bootstrap over tasks (10,000 resamples, 95\% percentile intervals).
For the Odysseys rubric average, tasks are resampled together with all of their rubric items.
\cref{tab:bootstrap} reports the intervals for the final model, and \cref{tab:paired_bootstrap} reports paired bootstrap intervals for the differences between consecutive training stages, in which the same resampled tasks are used for both models.

All capability improvements from Stage~2 SFT to RL are significant ($p < 10^{-3}$), with lower confidence bounds between 5.5 and 15.0 points; the decrease in the WTB-Refusals refusal rate is also significant ($p = 0.002$).
From Stage~1 to Stage~2, the gains on both WebTailBench2 metrics and on WTB-Refusals are significant, the gains on DeepShop and Online-Mind2Web are marginally significant ($p = 0.04$), and the decrease on Odysseys is not distinguishable from zero.
For the Stage~1 and Stage~2 models, Online-Mind2Web and WTB-Refusals are evaluated three times, and the per-task outcome is the mean over the three runs.

\begin{table}[t]
\centering
\footnotesize
\begin{tabular}{lcc}
\toprule
Benchmark & Score & 95\% CI \\
\midrule
WebVoyager & 93.1 & [90.9, 95.0] \\
Online-Mind2Web & 63.0 & [57.3, 68.3] \\
DeepShop & 68.0 & [60.7, 75.3] \\
WebTailBench2 (process) & 51.7 & [47.6, 55.7] \\
WebTailBench2 (outcome) & 32.7 & [29.1, 36.5] \\
Odysseys (rubric avg) & 58.4 & [53.0, 63.8] \\
Odysseys (perfect) & 34.5 & [28.0, 41.0] \\
WTB-Refusals & 91.0 & [85.6, 95.5] \\
\bottomrule
\end{tabular}
\caption{\textbf{Bootstrap confidence intervals for \ourmodel (RL).} Task-level bootstrap with 10,000 resamples.}
\label{tab:bootstrap}
\end{table}

\begin{table}[t]
\centering
\footnotesize
\begin{tabular}{lcccc}
\toprule
 & \multicolumn{2}{c}{Stage 1 $\rightarrow$ Stage 2} & \multicolumn{2}{c}{Stage 2 $\rightarrow$ RL} \\
\cmidrule(lr){2-3} \cmidrule(lr){4-5}
Benchmark & $\Delta$ & 95\% CI & $\Delta$ & 95\% CI \\
\midrule
Online-Mind2Web & +3.7 & [+0.1, +7.2] & +12.8 & [+7.8, +17.9] \\
DeepShop & +8.0 & [+0.7, +15.3] & +18.7 & [+9.3, +28.0] \\
WebTailBench2 (process) & +11.2 & [+6.7, +15.8] & +11.2 & [+6.4, +15.9] \\
WebTailBench2 (outcome) & +10.7 & [+7.1, +14.3] & +9.4 & [+5.5, +13.3] \\
Odysseys (rubric avg) & $-$1.8 & [$-$6.4, +2.9] & +19.0 & [+13.9, +23.9] \\
Odysseys (perfect) & $-$2.0 & [$-$7.5, +3.5] & +21.0 & [+15.0, +27.5] \\
\midrule
WTB-Refusals & +62.8 & [+55.0, +70.6] & $-$5.7 & [$-$10.2, $-$1.8] \\
\bottomrule
\end{tabular}
\caption{\textbf{Paired bootstrap intervals for differences between training stages.} Differences in percentage points, computed from unrounded scores; the same resampled tasks are used for both models.}
\label{tab:paired_bootstrap}
\end{table}

\clearpage
\section{Sample Training Trajectory}
\label{app:sample_trajectory}

\begin{figure*}[p]
\centering
\begin{minipage}{0.76\textwidth}
\centering
\includegraphics[width=\linewidth]{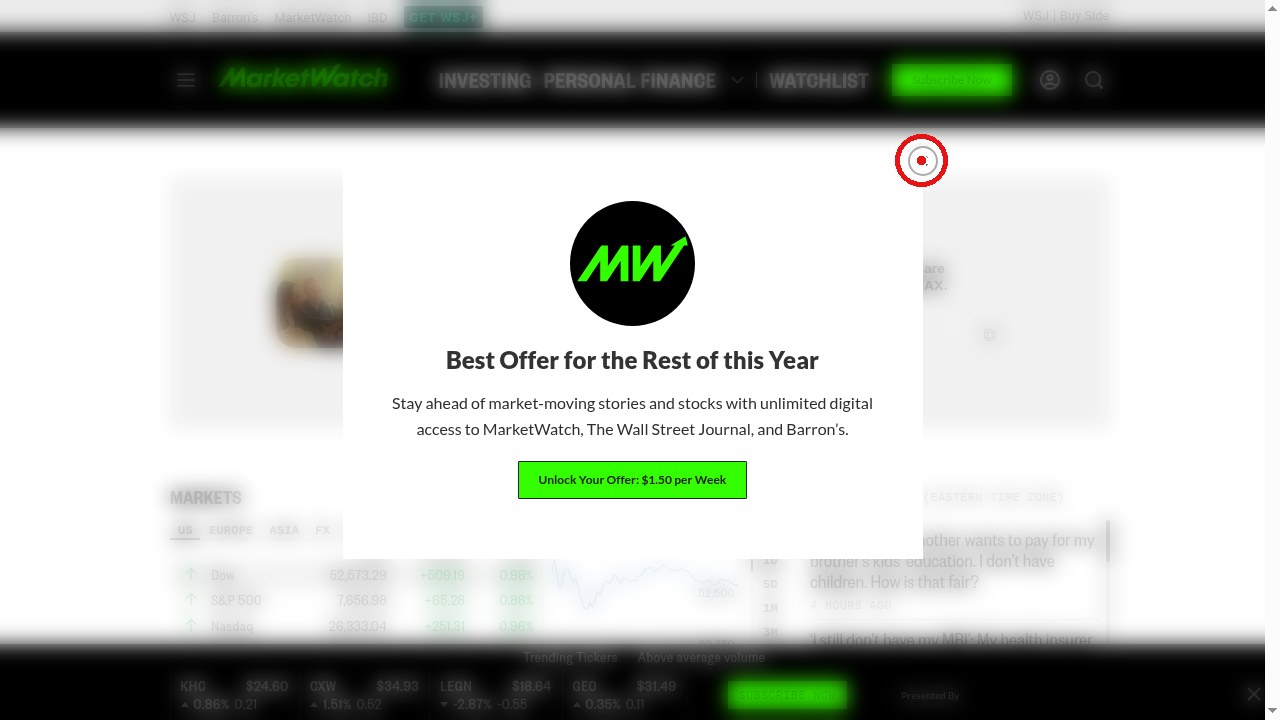}\\[3pt]
\raggedright\small
\textbf{Step 1.} \textit{Thought:} Clicking the element at (921, 160).\\[1pt]
\textit{Action:} \texttt{left\_click(719.5, 222.2)}
\end{minipage}
\par\vspace{10pt}
\begin{minipage}{0.76\textwidth}
\centering
\includegraphics[width=\linewidth]{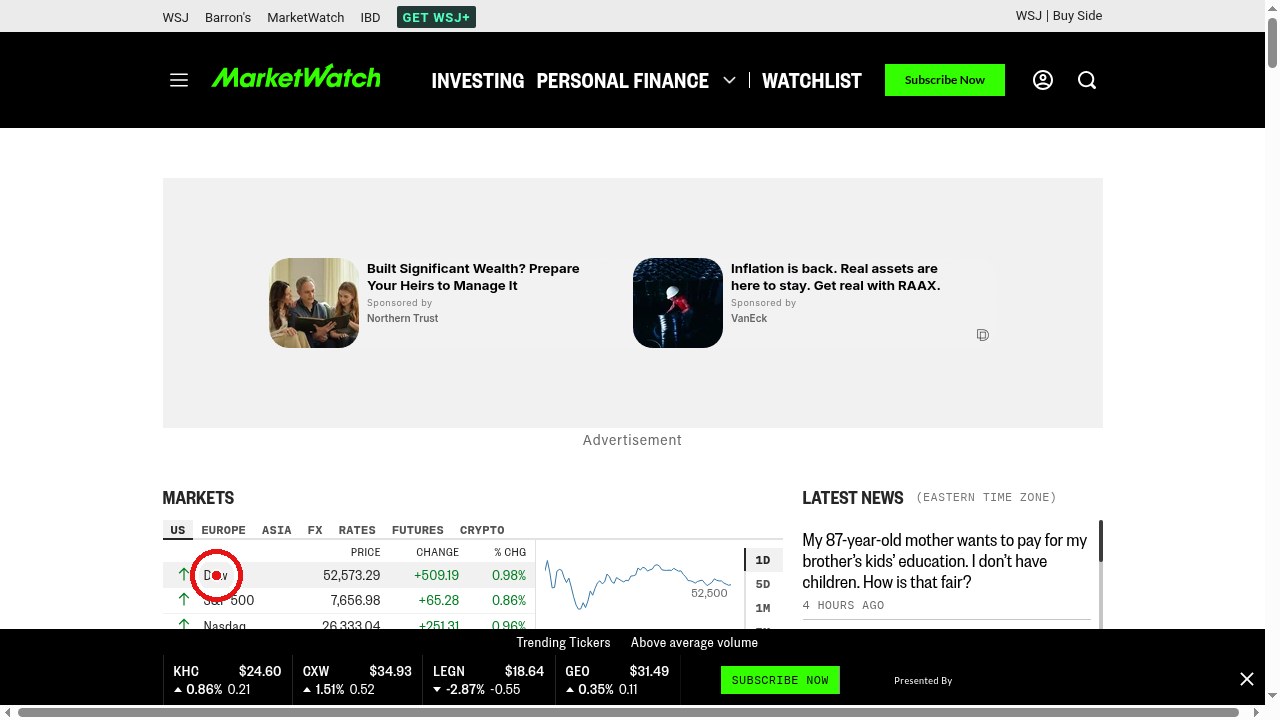}\\[3pt]
\raggedright\small
\textbf{Step 2.} \textit{Thought:} The modal was dismissed. Now I need to find the Dow Jones Industrial Average page. I could go to the market overview. The Dow entry in MARKETS section --- clicking ``Dow'' might go to the index page where I can see components/gainers. Let me click ``Dow'' at (216, 575).\\[1pt]
\textit{Action:} \texttt{left\_click(168.8, 798.6)}
\end{minipage}
\caption{\textbf{Sample training trajectory} from the harder-tasks subset of \ourdata, solved by the GLM-5.3-Flash teacher and judged successful by GPT-6 Luna. Task: \textit{``Identify the ticker symbol for the biggest percentage gainer in the Dow Jones Industrial Average on MarketWatch.''} Each step shows the screenshot the model observes, the teacher's thought, and the action the model is trained to emit as a \texttt{computer\_use} tool call. Red circles mark click locations. Action coordinates are normalized to 0--1000, while the teacher's thoughts refer to screenshot pixels (1280$\times$720); negative scroll values scroll down. Steps 1--2 of 12.}\label{fig:sample_trajectory}
\end{figure*}

\cref{fig:sample_trajectory} presents a complete training trajectory from the harder-tasks subset.
The teacher dismisses a pop-up, navigates to the index overview page, and locates the component table, which is sorted by percentage change.
After an erroneous click opens the quote page of a different component, the teacher returns to the table, opens the quote page of the top-ranked component to verify its ticker, and reports the answer.

\begin{figure*}[p]
\centering
\begin{minipage}{0.76\textwidth}
\centering
\includegraphics[width=\linewidth]{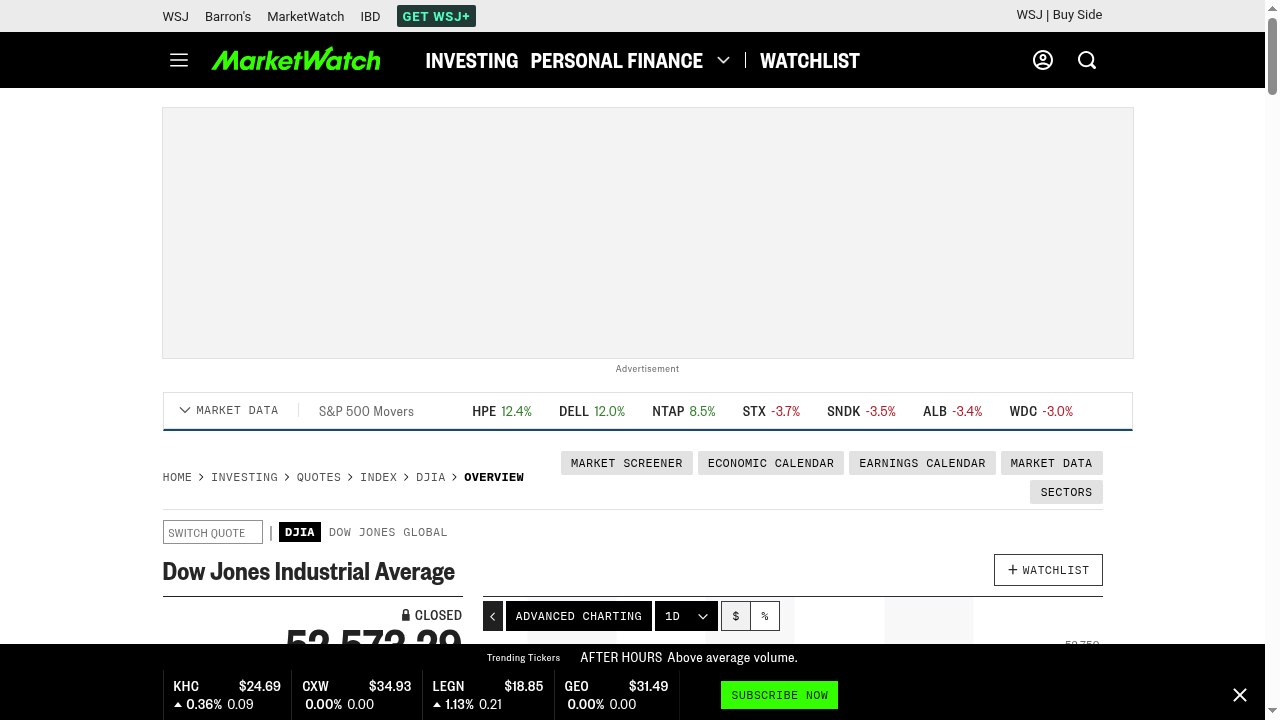}\\[3pt]
\raggedright\small
\textbf{Step 3.} \textit{Thought:} We're on DJIA overview page. Need components or movers. The DJIA page on MarketWatch has a ``COMPONENTS'' tab showing components with \% change, sortable. Let me scroll down to find tabs like OVERVIEW / PERFORMANCE / COMPONENTS. Scroll down.\\[1pt]
\textit{Action:} \texttt{scroll(-1000)}
\end{minipage}
\par\vspace{10pt}
\begin{minipage}{0.76\textwidth}
\centering
\includegraphics[width=\linewidth]{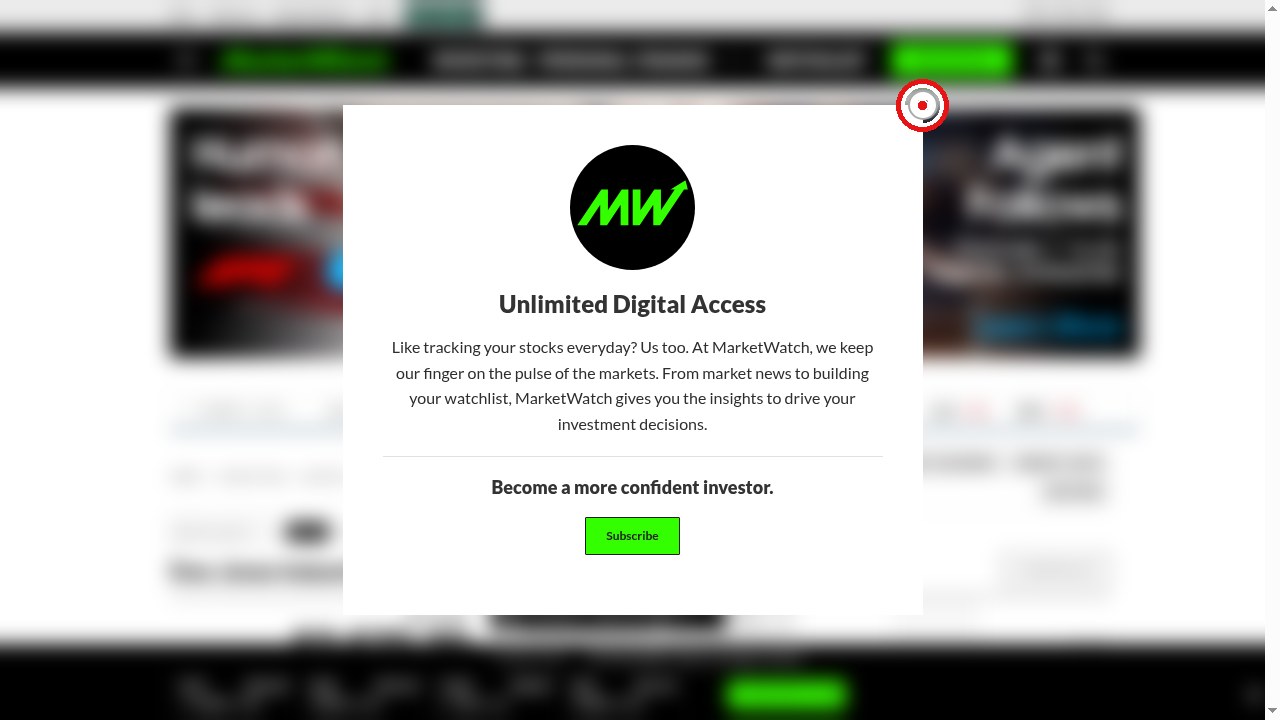}\\[3pt]
\raggedright\small
\textbf{Step 4.} \textit{Thought:} A modal reappeared. Close it, then continue to find DJIA components. I'll click the X at (922, 105).\\[1pt]
\textit{Action:} \texttt{left\_click(720.3, 145.8)}
\end{minipage}
\caption{\textbf{Sample training trajectory (continued).} Steps 3--4 of 12.}
\end{figure*}

\begin{figure*}[p]
\centering
\begin{minipage}{0.76\textwidth}
\centering
\includegraphics[width=\linewidth]{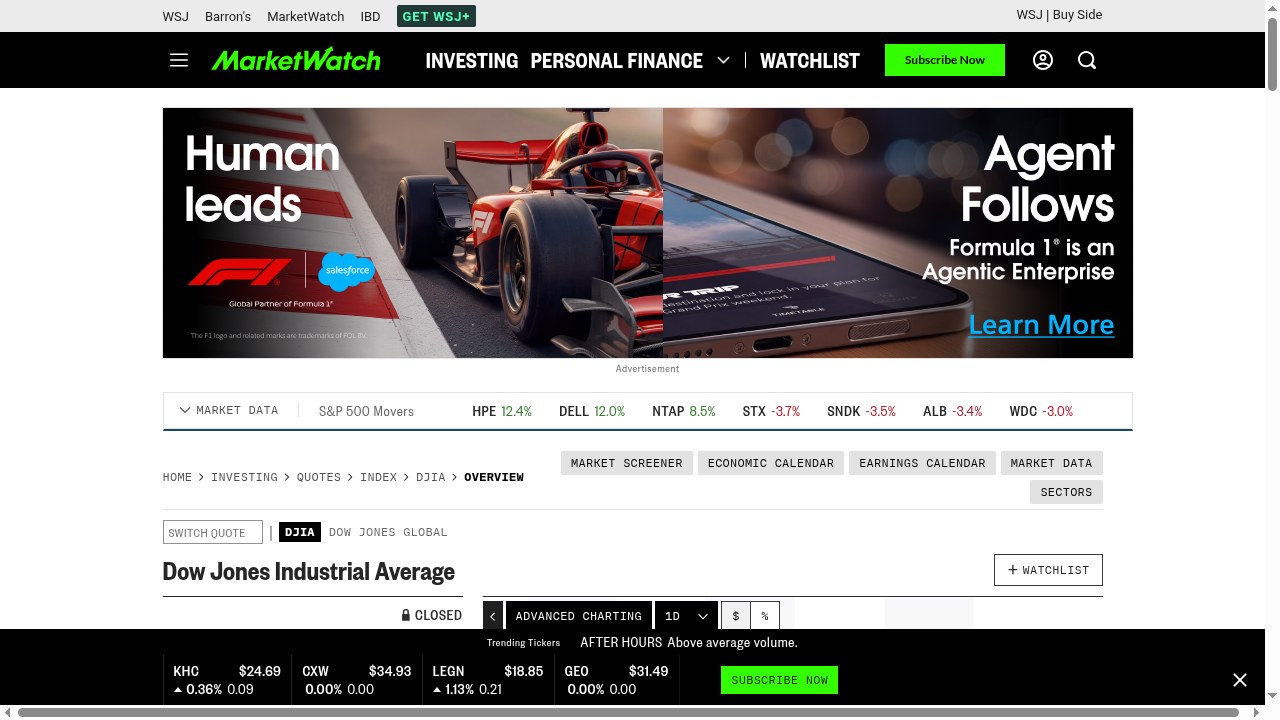}\\[3pt]
\raggedright\small
\textbf{Step 5.} \textit{Thought:} Modal closed. Now on DJIA overview page. I need to find components section. The MarketWatch index page has a ``Components'' section below, or I can click MARKET DATA dropdown. Let me scroll down to find components list.\\[1pt]
\textit{Action:} \texttt{scroll(-1000)}
\end{minipage}
\par\vspace{10pt}
\begin{minipage}{0.76\textwidth}
\centering
\includegraphics[width=\linewidth]{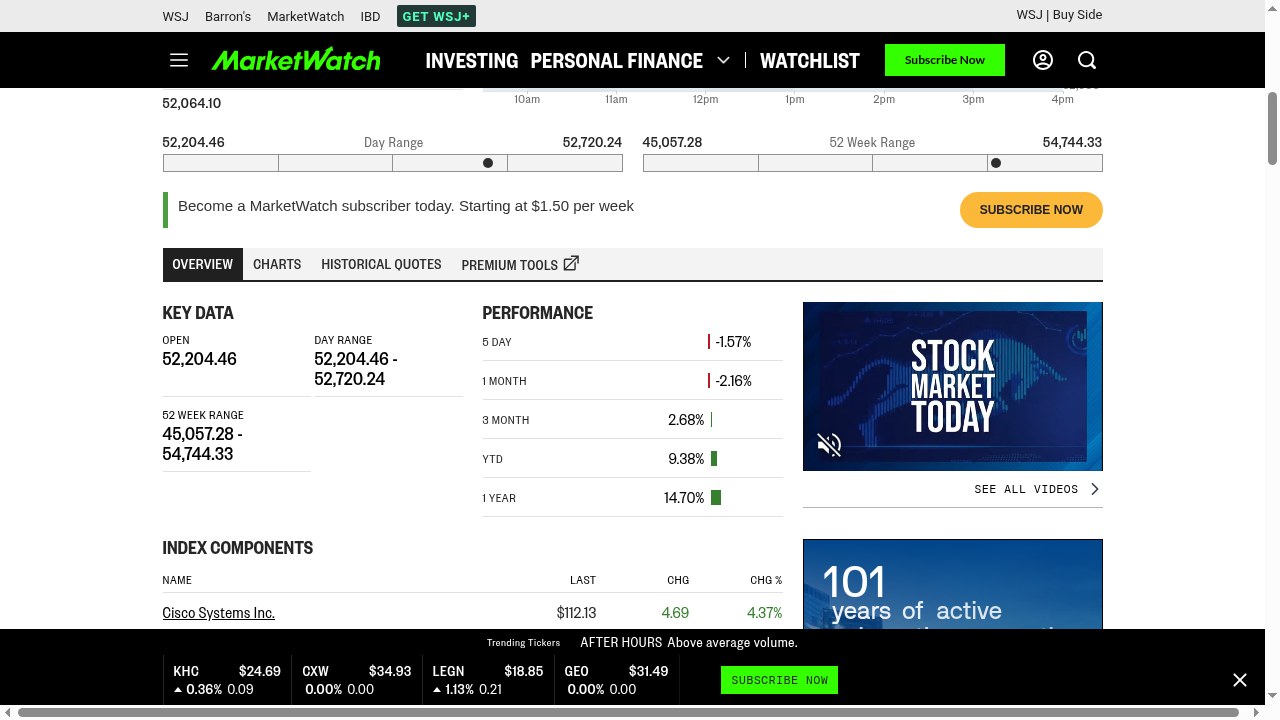}\\[3pt]
\raggedright\small
\textbf{Step 6.} \textit{Thought:} The INDEX COMPONENTS section shows Cisco Systems Inc up 4.37\%. I should scroll to see more components to confirm the biggest gainer, or check if components are sorted. Components list may be alphabetical; I need to see all to verify. Better to check if there's a ``more'' link. Scroll down.\\[1pt]
\textit{Action:} \texttt{scroll(-1000)}
\end{minipage}
\caption{\textbf{Sample training trajectory (continued).} Steps 5--6 of 12.}
\end{figure*}

\begin{figure*}[p]
\centering
\begin{minipage}{0.76\textwidth}
\centering
\includegraphics[width=\linewidth]{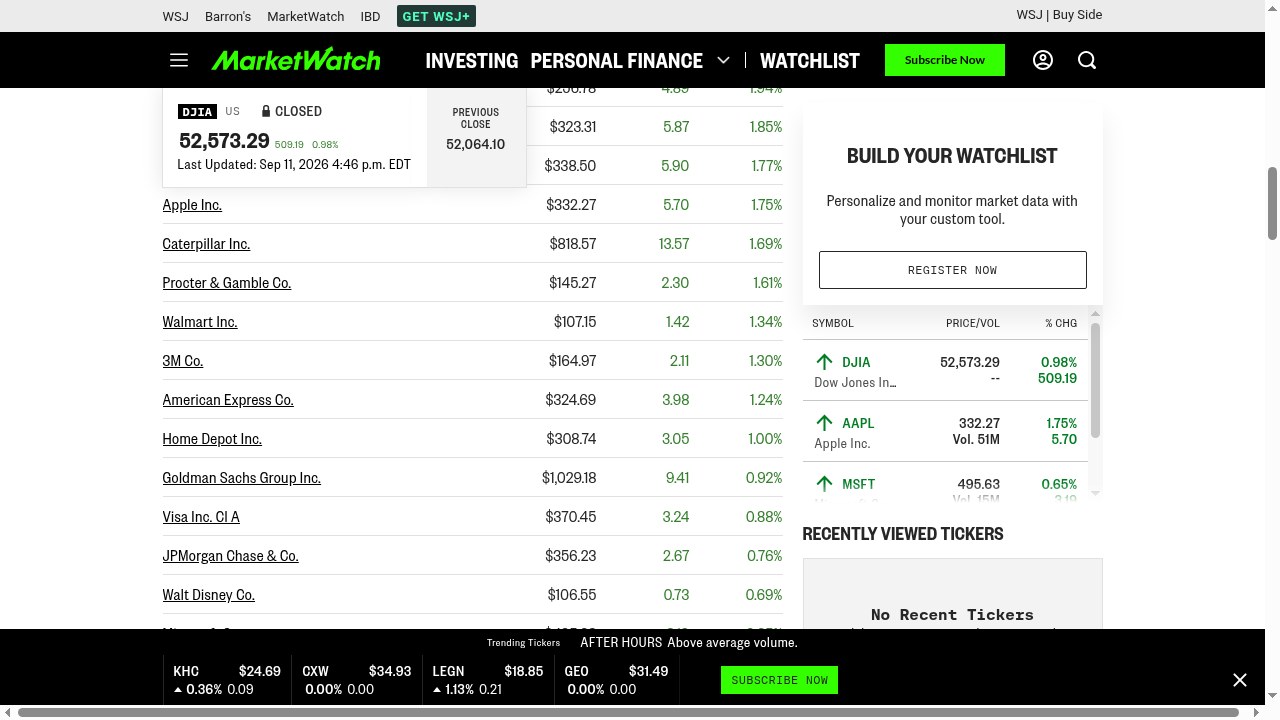}\\[3pt]
\raggedright\small
\textbf{Step 7.} \textit{Thought:} That doesn't match 4.37\% to 1.94\% unless there's another row hidden. The top row is partially cut (\$227.18, 4.68, 1.94\%). Actually maybe there were rows between: something at $\sim$3-2\%. The visible top row is cut off at top; the row above (Cisco) is off-screen. Hmm, but between Cisco 4.37\% and 1.94\% there could be rows hidden above. The row with \$227.18 at 1.94\% is cut. To confirm the biggest gainer, I should scroll up a bit to see the top of the components list. Let me scroll up $\sim$50\%.\\[1pt]
\textit{Action:} \texttt{scroll(400)}
\end{minipage}
\par\vspace{10pt}
\begin{minipage}{0.76\textwidth}
\centering
\includegraphics[width=\linewidth]{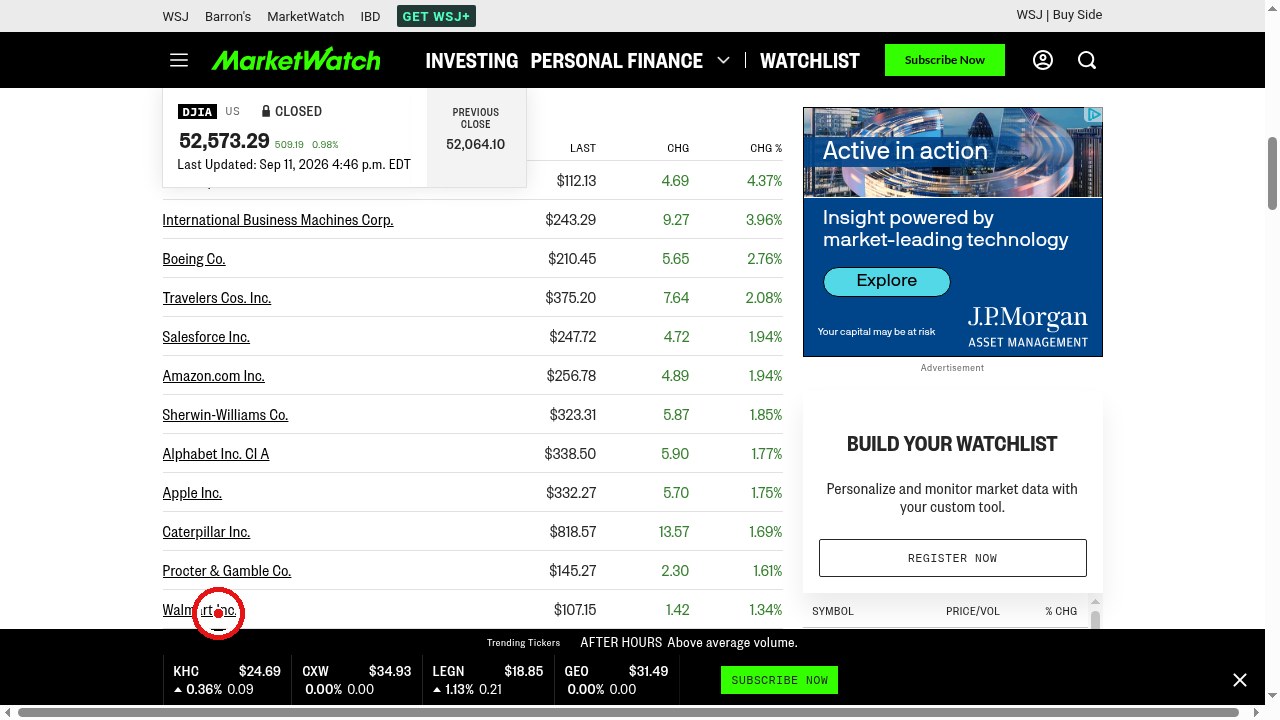}\\[3pt]
\raggedright\small
\textbf{Step 8.} \textit{Thought:} It could just be alphabetical and coincidence. No --- the order is clearly descending by \%. So CSCO is the biggest gainer. I could verify by scrolling up to confirm Cisco is at top, but earlier screenshot showed Cisco as the first row with 4.37\%. The top row above IBM is partially visible at 4.37\% = Cisco. Answer: CSCO. Actually, let me confirm the ticker symbol by clicking on Cisco? The list shows names, not tickers. But Cisco's ticker is well known: CSCO. To be safe, I could click on Cisco Systems Inc to see its quote page with ticker. That's one step. Let's do it.\\[1pt]
\textit{Action:} \texttt{left\_click(170.3, 851.4)}
\end{minipage}
\caption{\textbf{Sample training trajectory (continued).} Steps 7--8 of 12.}
\end{figure*}

\begin{figure*}[p]
\centering
\begin{minipage}{0.76\textwidth}
\centering
\includegraphics[width=\linewidth]{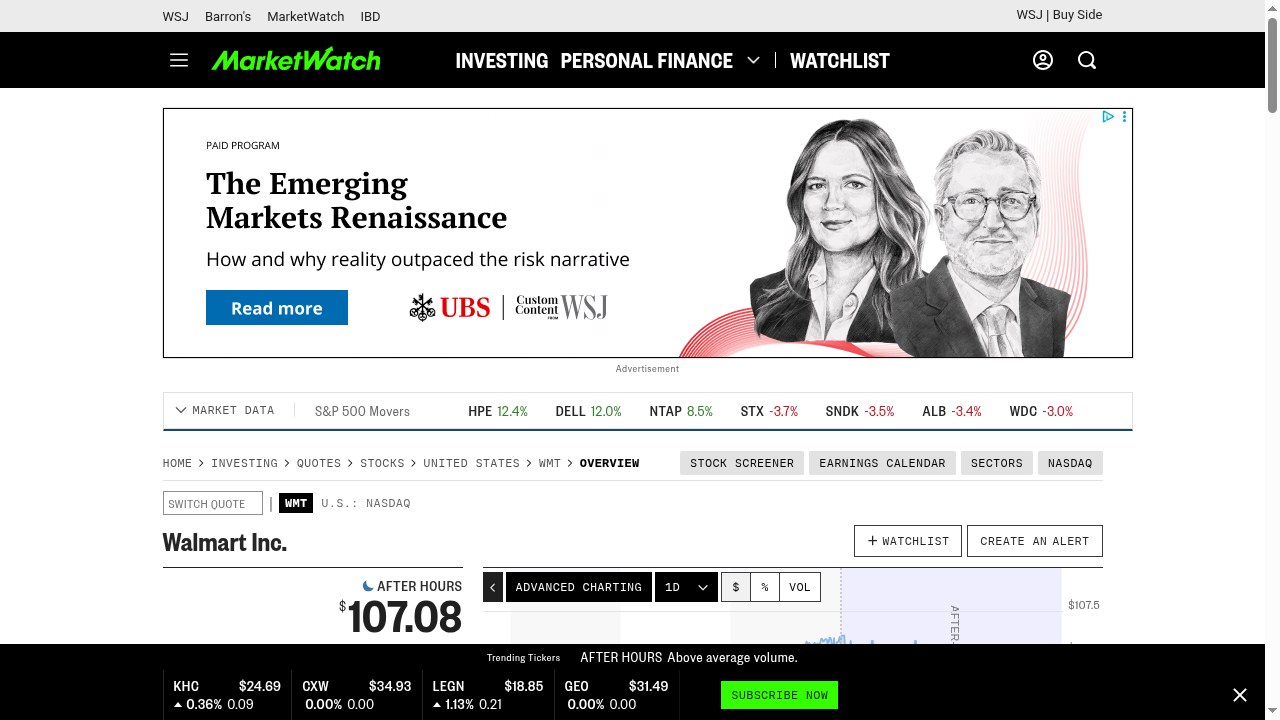}\\[3pt]
\raggedright\small
\textbf{Step 9.} \textit{Thought:} Actually the click at (218, 613) --- in the screenshot from step 8's prior state, (218,613) might have been Walmart Inc. row. Hmm. Anyway, I can just click the ``WMT'' breadcrumb? No --- I want Cisco. Easier: go back to DJIA components page and click Cisco Systems Inc. Let me press go\_back.\\[1pt]
\textit{Action:} \texttt{history\_back()}
\end{minipage}
\par\vspace{10pt}
\begin{minipage}{0.76\textwidth}
\centering
\includegraphics[width=\linewidth]{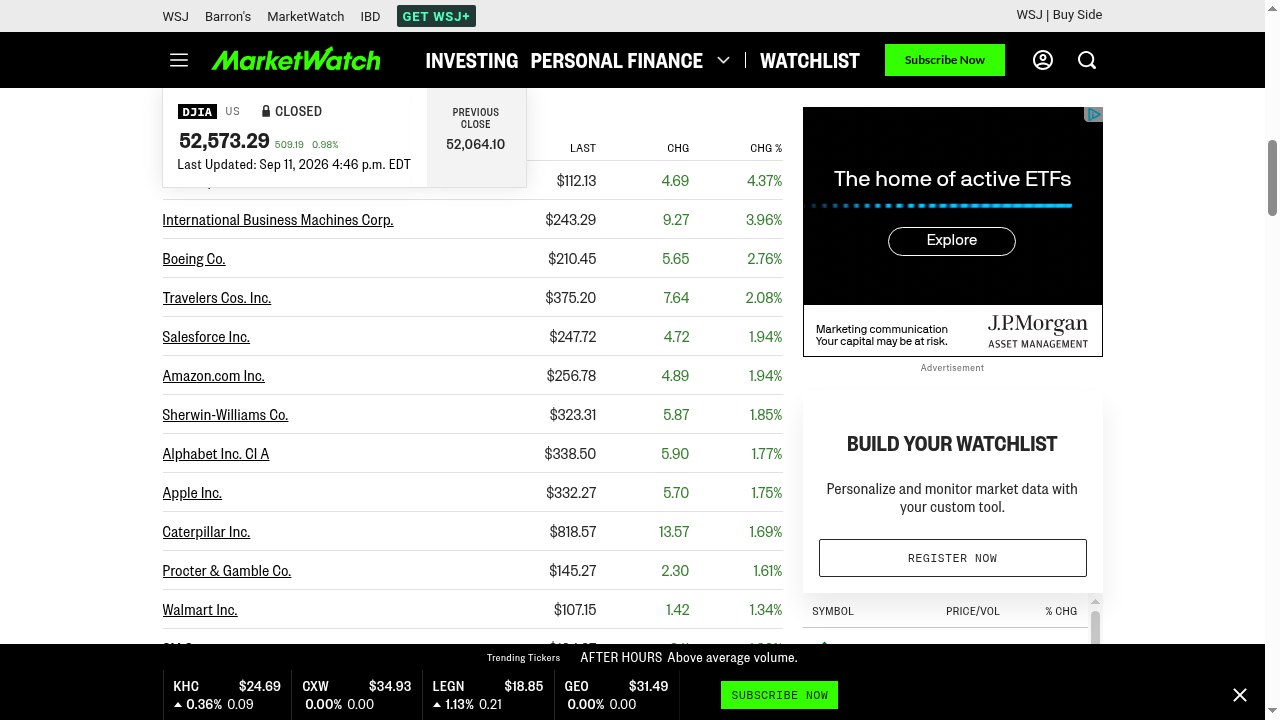}\\[3pt]
\raggedright\small
\textbf{Step 10.} \textit{Thought:} We're back on DJIA page. Components sorted descending by \% change; top row cut off showing \$112.13, +4.69, 4.37\% --- that's Cisco (CSCO). Earlier we saw ``Cisco Systems Inc up 4.37\%'' as first row. To confirm the ticker, click on the top row (currently hidden behind header). The row with 4.37\% is at y$\sim$180 but the name is cut off. Let me scroll up slightly to see the top row's name, then click it to verify ticker CSCO.\\[1pt]
\textit{Action:} \texttt{scroll(150)}
\end{minipage}
\caption{\textbf{Sample training trajectory (continued).} Steps 9--10 of 12.}
\end{figure*}

\begin{figure*}[p]
\centering
\begin{minipage}{0.76\textwidth}
\centering
\includegraphics[width=\linewidth]{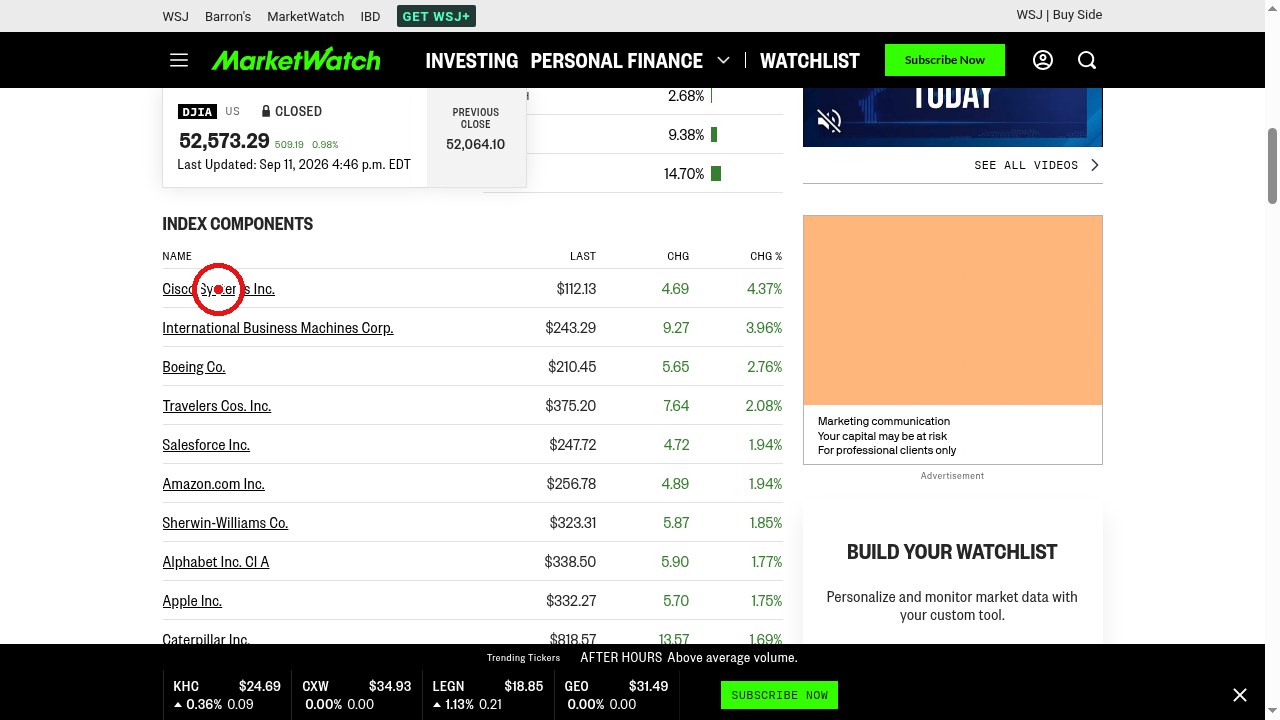}\\[3pt]
\raggedright\small
\textbf{Step 11.} \textit{Thought:} The current screenshot shows the INDEX COMPONENTS section with Cisco Systems Inc. at the top, +4.37\%. That confirms the biggest gainer is Cisco. Clicking Cisco's link would show ticker CSCO. Click on ``Cisco Systems Inc.'' at (218, 289).\\[1pt]
\textit{Action:} \texttt{left\_click(170.3, 401.4)}
\end{minipage}
\par\vspace{10pt}
\begin{minipage}{0.76\textwidth}
\centering
\includegraphics[width=\linewidth]{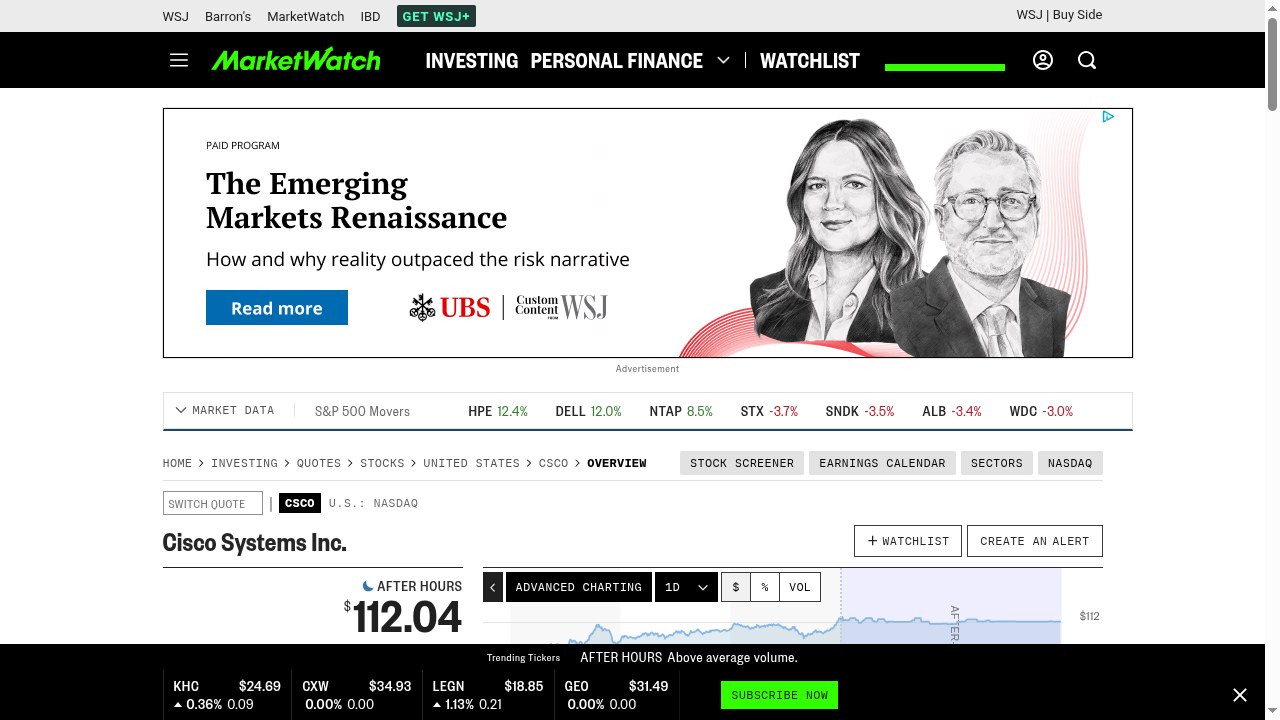}\\[3pt]
\raggedright\small
\textbf{Step 12.} \textit{Thought:} Confirmed: Cisco Systems Inc. page with ticker CSCO. It was top DJIA component gainer at +4.37\%. Answer.\\[1pt]
\textit{Action:} \texttt{terminate(}``CSCO --- Cisco Systems Inc. was the biggest percentage gainer in the Dow Jones Industrial Average on MarketWatch, up 4.37\%, topping the DJIA Index Components list (ahead of IBM at 3.96\% and Boeing at 2.76\%); its quote page confirms the ticker CSCO on Nasdaq.''\texttt{)}
\end{minipage}
\caption{\textbf{Sample training trajectory (continued).} Steps 11--12 of 12.}
\end{figure*}

\end{document}